%% file: main.tex
\documentclass[10pt,twocolumn,letterpaper]{article}

\usepackage{cvpr}              

\input{preamble}

\definecolor{cvprblue}{rgb}{0.21,0.49,0.74}
\usepackage[pagebackref,breaklinks,colorlinks,allcolors=cvprblue]{hyperref}

\usepackage{multirow}
\usepackage{array}
\newcolumntype{V}{%
  !{\hspace{0.5em}\vrule width 0.45pt\hspace{0.5em}}%
}

\def\confName{CVPR}
\def\confYear{2027}

\title{RoboMetriX: Benchmarking Metric-Constrained Manipulation for Vision-Language Models}

\author{
Yuchen Gong\textsuperscript{1}\quad Yi Zhang\textsuperscript{2}\quad Jiahui Xu\textsuperscript{1}\quad Junhao Li\textsuperscript{1}\\
Xin Wen\textsuperscript{1}\quad Fengjun Zhong\textsuperscript{1}\quad Ruihao Gong\textsuperscript{1}\quad Geng Wu\textsuperscript{3}\\
Richard Jiarui Tong\textsuperscript{4}\quad ShuJie Wang\textsuperscript{5}\quad Zhongliang Qiao\textsuperscript{5}\quad Xianglong Liu\textsuperscript{1}\\[0.4em]
{\normalsize \textsuperscript{1}\href{https://buaa.edu.cn}{Beihang University}, China\quad
\textsuperscript{2}\href{https://independent-researcher.org}{Independent}, China\quad
\textsuperscript{3}\href{https://sensetime.com}{SenseTime}, China}\\
{\normalsize \textsuperscript{4}\href{https://ieee.org}{IEEE}, US\quad
\textsuperscript{5}\href{https://xiaoyubot.com}{Xiaoyu Robotics}, China}
}

\usepackage{subfiles}

\begin{document}
\maketitle
\input{sec/0_abstract}    
\input{sec/1_intro}

\input{sec/2_related_work}
\input{sec/3_method}
\input{sec/4_experiments}

\input{sec/5_conclusion}
\input{sec/6_llm_usage}
{
    \small
    \bibliographystyle{ieeenat_fullname}
    \bibliography{main}
}

\subfile{sec/X_suppl}

\end{document}

%% file: preamble.tex
\newcommand{\bench}{RoboMetriX}

\usepackage{graphicx}
\usepackage{float}
\usepackage[colaction]{multicol}
\usepackage{placeins}
\usepackage{adjustbox}

\usepackage[most]{tcolorbox}
\definecolor{TakeawayOrange}{RGB}{230, 126, 34}
\newtcolorbox[auto counter]{takeawaybox}[1][]{
  enhanced,
  boxrule=0.8pt,
  colframe=TakeawayOrange,
  colback=yellow!10!white,
  colupper=black,
  fonttitle=\bfseries,
  coltitle=TakeawayOrange,
  title={Finding \thetcbcounter},
  attach title to upper,
  after title={\quad},
  arc=1mm,
  drop shadow={black!10!white},
  left=2mm, right=2mm, top=1mm, bottom=1mm,
  #1
}

%% file: sec/0_abstract.tex
\begin{abstract}
General-purpose vision-language models (VLMs) show promise in robotic manipulation, yet their ability to satisfy explicit metric goals remains largely unexamined. Satisfying such goals requires both interactive metric reasoning to acquire physical measurements and metric-grounded execution to translate them into manipulation outcomes. To evaluate these capabilities, we introduce RoboMetriX, comprising 20 manipulation tasks with episode-varying numerical constraints on lengths, angles, areas, and volumes. Two paired evaluation protocols, Embodied Metric QA and Metric-Constrained Execution, assess these respective capabilities in matched initial scenes. The benchmark is supported by a unified framework for generating assets with specified physical dimensions, constructing tasks, and automating model evaluation. Our analysis of nine frontier VLMs across 3,600 trajectories reveals that leading models actively turn the robot into a measuring instrument, using controlled motion, visual alignment, and physical interaction to establish metric references. Despite their promise in metric reasoning, these models remain less reliable at realizing the instructed physical outcomes, revealing a persistent gap between metric understanding and execution. By revealing the potential and limitations of current VLMs, RoboMetriX offers insights to guide future progress toward reliable metric-constrained manipulation. Our \href{https://anonymous.4open.science/r/RoboMetriX-E8DC/}{benchmark and framework} will be open-sourced.
\end{abstract}

%% file: sec/1_intro.tex
\section{Introduction}
\label{sec:intro}



GPT-6 Astra showcases the manipulation capabilities of general-purpose models, offering a promising alternative to vision-language-action (VLA)~\cite{pmlr-v270-kim25c,BlackK-RSS-25,pmlr-v305-black25a,ICLR2026_630d2938,pmlr-v229-zitkovich23a,ICLR2025_49f80e4d} and world-action-model (WAM)~\cite{ICLR2026_748becc4,LiL-RSS-26,ye2026dreamzero,Bi_2026_CVPR,yuan2026fastwam,ZhuC-RSS-25} approaches that rely on robot-specific training. Without task-specific policy fine-tuning,
it directly generates end-effector motion targets from visual observations and robot-state feedback. On RoboDojo-Sim~\cite{chen2026robodojo}, it outperforms all VLA- and WAM-based policies in the reported comparison~\cite{zhang2026unexpected}. These results highlight the potential of general-purpose models to translate visual understanding and reasoning into effective robot actions, paving the way toward generalist embodied agents.

Despite these advances, existing manipulation benchmarks rarely evaluate agents' ability to satisfy explicit metric goals. Real-world manipulation often requires more than achieving a qualitative goal: a stable stack of boxes, for example, must also fit within a shelf's 40 cm height limit. This constraint requires \textbf{interactive metric reasoning} to determine box dimensions from visual observations, robot-state feedback, and interaction, as well as \textbf{metric-grounded execution} to select and stably stack a suitable combination of boxes. These complementary capabilities remain unexamined in existing evaluations.

\begin{figure*}
    \centering
    \includegraphics[width=1\linewidth]{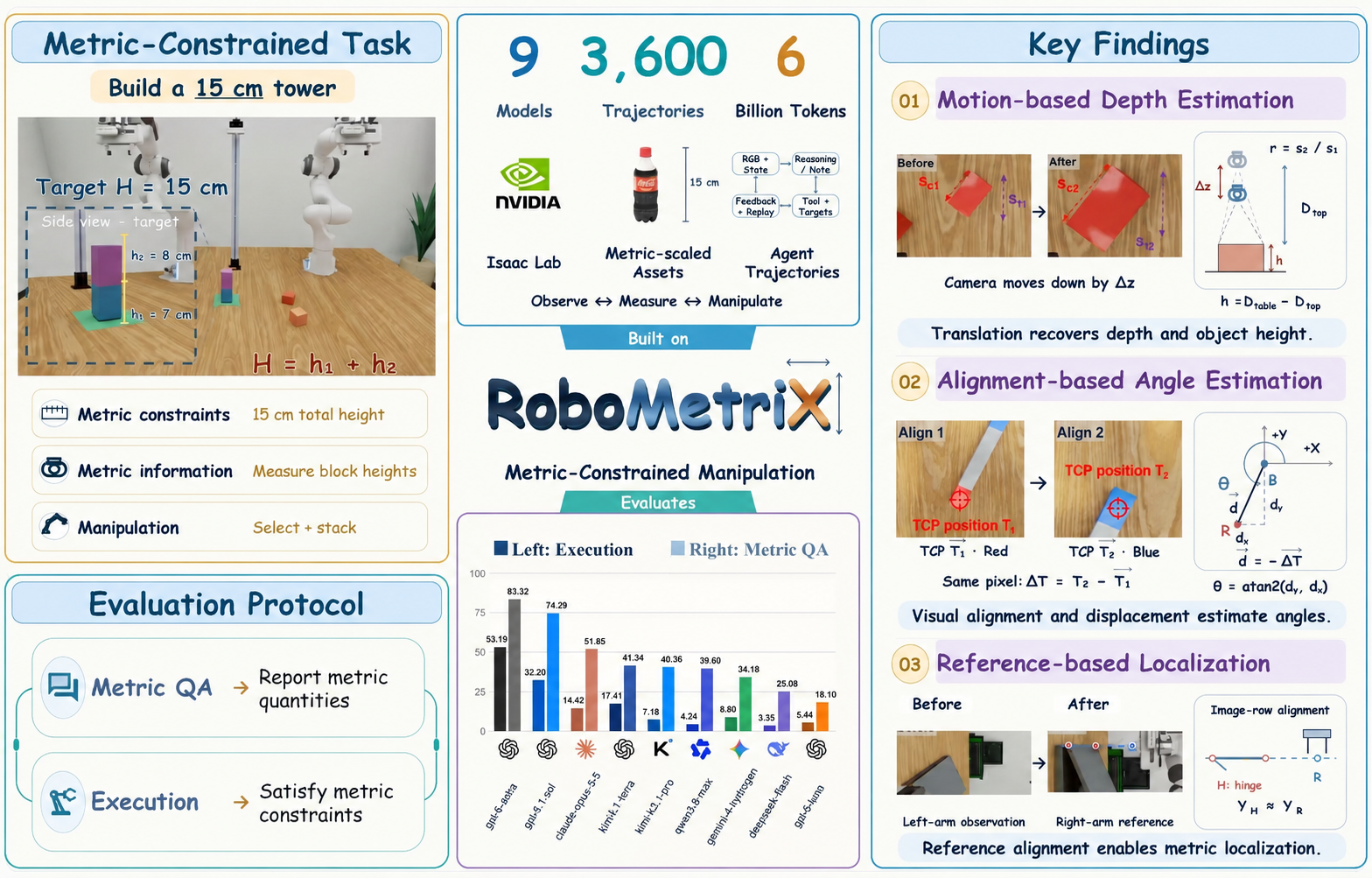}
    \caption{Overview of RoboMetriX. Our benchmark pairs embodied metric question answering with metric-constrained execution to evaluate how VLM agents acquire physical measurements through interaction and translate them into constraint-satisfying manipulation.}
    \label{fig_mainarc}
\end{figure*}

To address this gap, we introduce \bench{}, a benchmark of 20 parameterized manipulation tasks with explicit metric goals (Fig.~\ref{fig_mainarc}). Each task combines three components: (1) \textit{Metric Constraints} specify numerical requirements on lengths, angles, areas, or volumes; (2) \textit{Environment Metric Information} includes scene properties needed to satisfy these requirements, such as object dimensions, motion directions, and reference positions; and (3) \textit{Metric-Grounded Manipulation} requires agents to use this information to select and execute appropriate actions. Across episodes, instructions specify different numerical targets (e.g., object lengths or stacking heights), requiring agents to adapt their reasoning and actions to varying constraints.


To assess interactive metric reasoning and metric-grounded execution, we design two paired evaluation protocols with matched initial scenes and a shared observation and action interface.
(1) \textit{Embodied Metric QA} asks agents to report task-relevant physical quantities, allowing them to gather evidence through robot control.
(2) \textit{Metric-Constrained Execution} requires agents to use metric information to achieve the instructed physical outcome, scored by metric accuracy under task-specific validity conditions.
Together with interaction trajectories, these evaluations help characterize the gap between acquiring metric information and using it to satisfy numerical manipulation goals.


We evaluate nine frontier VLMs under both protocols, consuming approximately 6.03 billion tokens at an API cost of US\$6,500, and analyze 3,600 interaction trajectories.
Our analysis reveals that leading models acquire metric information through motion-induced image changes, visual alignment, and actively constructed physical references, combining visual observations with robot feedback to infer physical quantities.
Despite their promise in metric reasoning, these models remain less reliable at achieving the instructed physical outcomes, highlighting a persistent gap between metric understanding and execution.


Our contributions are summarized as follows:
\begin{itemize}
    \item We introduce \bench{}, pairing interactive measurement with execution in matched scenes across 20 tasks to assess how agents acquire and apply metric information under varying numerical constraints.

    \item Through nine VLMs and 3,600 trajectories, we identify how agents turn robot motion and physical interaction into measurement references, while revealing a persistent gap between metric understanding and execution.

    \item We provide an open-source framework that generates assets with specified physical dimensions from an image, enabling size-varied task instances from the same visual source, with flexible model integration, automated batch evaluation, and trajectory and latency analysis.
\end{itemize}

%% file: sec/2_related_work.tex
\section{Related Work}
\label{sec:related_work}

\input{sec/intro_comparison}

\subsection{Embodied Agents and LLM-as-Policy}

Recent studies demonstrate the potential of general-purpose VLMs for embodied control and reasoning. Closed-loop control methods combine visual observations with robot-state feedback for action generation, geometric grounding, and execution monitoring without task-specific fine-tuning~\cite{zhang2026unexpected,li2026motormind,zhou2026gptgear}. Complementary embodied reasoning models support spatial understanding, task planning, and progress estimation~\cite{geminirobotics2025robotics15}. Our RoboMetriX evaluates whether VLMs can acquire metric information through such feedback and use it to satisfy explicit numerical manipulation constraints.

\subsection{Embodied Manipulation Benchmarks}



Embodied manipulation benchmarks primarily assess task completion across diverse scenarios~\cite{james2020rlbench,mees2022calvin,liu2023libero}. Recent efforts extend evaluation to active perception and spatial reasoning~\cite{hong2026esibench,zhang2026vabench}, as well as geometric constraints and precision-sensitive procedures~\cite{zhou2026gptgear,wu2026labimus}. However, as summarized in Table~\ref{tab:benchmark-comparison}, current manipulation benchmarks provide either no explicit numerical goals or fixed targets, limiting evaluation of sensitivity to instructed target values. \bench{} instead varies numerical targets within each task, testing whether agents adjust their manipulation to satisfy quantitative constraints rather than merely achieve a qualitatively correct outcome.

\subsection{Spatial Reasoning Benchmarks}



Current spatial reasoning benchmarks either assess spatial relations and metric quantities from static images~\cite{song2025robospatial,liao2024reasoning,xi2026metric} or connect spatial QA with interaction and manipulation contexts~\cite{hong2026esibench,chen2026behaviorspatial}. However, as shown in Table~\ref{tab:benchmark-comparison}, none of the compared benchmarks combines active metric QA with episode-varying numerical goals, limiting assessment of how agents acquire and apply metric information under changing requirements. \bench{} integrates these features within paired task contexts, enabling joint evaluation of interactive metric understanding and numerical goal satisfaction.

%% file: sec/intro_comparison.tex
\begin{table}[t]
    \centering
    \caption{\textbf{Comparison of spatial reasoning and manipulation benchmarks.} Metric QA concerns numerical physical quantities, while mixed QA also includes qualitative questions. Active QA allows interaction. Numeric goal may be fixed or vary across episodes. Paired QA and execution share task contexts.}
    \label{tab:benchmark-comparison}
    \footnotesize
    \setlength{\tabcolsep}{2pt}
    \begin{tabular*}{\columnwidth}{@{\extracolsep{\fill}}lccc@{}}
        \toprule
        \textbf{Benchmark} &
        \textbf{QA protocol} &
        \textbf{Numeric goal} &
        \textbf{Paired} \\
        \midrule
        \multicolumn{4}{@{}l}{\textit{Static visual reasoning}} \\
        RoboSpatial-Val~\cite{song2025robospatial}      & Spatial (visual) & --         & -- \\
        SpatialRGPT-Bench~\cite{NEURIPS2024_f38cb4cf}   & Mixed (visual)   & --         & -- \\
        Q-Spatial Bench~\cite{liao2024reasoning}        & Metric (visual)  & --         & -- \\
        Metric-Bench~\cite{xi2026metric}                & Metric (visual)  & --         & -- \\
        \midrule
        \multicolumn{4}{@{}l}{\textit{Embodied evaluation}} \\
        ESI-Bench~\cite{hong2026esibench}                & Spatial (active) & --          & -- \\
        BEHAVIOR-Spatial~\cite{chen2026behaviorspatial}  & Spatial (visual) & None given  & $\checkmark$ \\
        LIBERO~\cite{liu2023libero}                      & --               & None given  & -- \\
        RoboSPA~\cite{fan-etal-2026-robospa}             & --               & None given  & -- \\
        VA-Bench~\cite{zhang2026vabench}                 & --               & None given  & -- \\
        LIBERO-GeoMotion~\cite{zhou2026gptgear}          & --               & None given  & -- \\
        RoboDojo-Sim~\cite{chen2026robodojo}             & --               & Fixed       & -- \\
        Labimus~\cite{wu2026labimus}                    & --               & Fixed       & -- \\
        \midrule
        \textbf{\bench{} (ours)} & \textbf{Metric (active)} & \textbf{Varied} & $\checkmark$ \\
        \bottomrule
    \end{tabular*}
\end{table}

%% file: sec/3_method.tex
\section{The \bench{} Benchmark}
\label{sec:bench}


\bench{} evaluates two complementary aspects of embodied metric competence: reasoning about metric information through interaction and satisfying numerical constraints through manipulation. It comprises 20 parameterized tasks with explicit requirements on physical quantities such as distances and angles. Each scene supports both metric question answering and task execution, enabling evaluation in a shared physical context.

\subsection{Benchmark Objectives}
\label{sec:objectives}

\paragraph{Interactive Metric Reasoning.}
This objective evaluates an agent's ability to develop an accurate quantitative understanding of the physical world through embodied interaction. It focuses on the ability to infer and interpret measurable physical properties, and to make metric judgments consistent with their actual values. It further emphasizes the ability to resolve uncertainty and refine these judgments through continued interaction.

\paragraph{Metric-Grounded Execution.}
This objective evaluates an agent's ability to realize quantitatively specified goals through embodied action. It focuses on translating numerical requirements into physical behavior that produces outcomes satisfying the intended metric conditions. It further emphasizes the ability to adapt this behavior as interactions unfold while remaining guided by the specified quantitative goals.

\subsection{Task Design}
\label{sec:design}

\begin{figure}[t]
    \centering
    \includegraphics[width=\columnwidth]{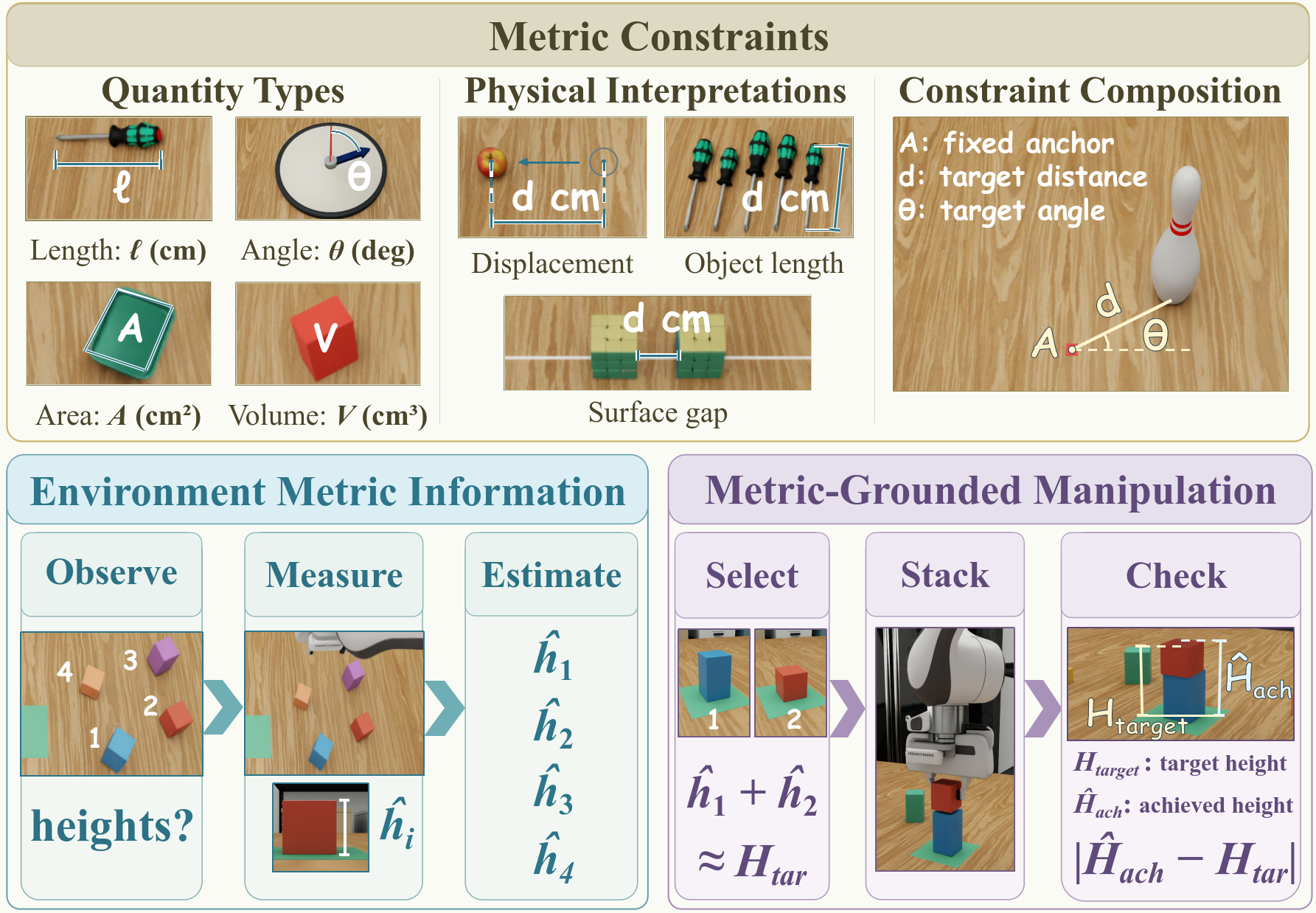}
    \caption{\textbf{Task design in \bench{}.} Tasks are organized around metric constraints, environment metric information, and metric-grounded manipulation, requiring agents to infer metric quantities and use them to achieve numerically specified targets.}
    \label{fig:task-design}
\end{figure}

As illustrated in Fig.~\ref{fig:task-design}, each task in \bench{} is designed around three components: metric constraints, environment metric information, and metric-grounded manipulation. The instruction specifies numerical constraints on the desired physical outcome. To satisfy these constraints, models must obtain the necessary metric information from the environment and use it to determine and execute appropriate manipulation actions.

\paragraph{Metric Constraints.}
Metric constraints define the quantitative requirements of a manipulation task. We design them along three dimensions: quantity types $\tau_j$, physical interpretations $\mu_j$, and constraint composition $\mathcal{K}$, as illustrated in Fig.~\ref{fig:task-design}.
Each individual constraint additionally specifies a target value $v_j$. We represent the $j$-th constraint as
\begin{equation}
\kappa_j = (\tau_j, \mu_j, v_j),
\label{eq:metric_constraint}
\end{equation}
where $\tau_j\in\{\text{length},\text{angle},\text{area},\text{volume}\}$ denotes the physical quantity type, $\mu_j$ specifies its task-dependent physical interpretation, and $v_j$ is the target value.
The interpretation $\mu_j$ identifies what is measured and its geometric reference, such as an object's physical extent, displacement along a specified axis, separation between two surfaces, or angle relative to a reference direction.
For example, ``open the drawer by 10 cm'' corresponds to $\tau_j=\text{length}$, $\mu_j=\text{drawer displacement from the closed position}$, and $v_j=10\,\mathrm{cm}$.
A task may impose one or multiple constraints that must be satisfied simultaneously:
\begin{equation}
\mathcal{K} = \{\kappa_j\}_{j=1}^{J}, \qquad J \geq 1.
\label{eq:constraint_set}
\end{equation}

\paragraph{Environment Metric Information.}
Satisfying metric constraints requires task-relevant scene information, such as object dimensions, motion directions, and reference positions. We denote this information by
\begin{equation}
\mathbf{m}_{\mathcal{K}}
= \Phi_{\mathcal{K}}(\mathcal{E},x_0),
\label{eq:environment_metric}
\end{equation}
where $\mathcal{E}$ is the environment geometry, $x_0$ is the initial scene state, and $\Phi_{\mathcal{K}}$ maps them to the physical quantities relevant to constraints $\mathcal{K}$. For example, moving an object along a track requires the track's orientation, while placement relative to two anchors requires their positions.

The agent must infer these quantities through observation and interaction. We denote its estimates by $\widehat{\mathbf{m}}_{\mathcal{K}}$, obtained from an interaction history $h$ comprising visual observations, robot-state feedback, and actions.

\paragraph{Metric-Grounded Manipulation.}
The final component concerns the physical realization of metric constraints. We design tasks that require different manipulation decisions depending on the numerical targets and scene geometry. For example, achieving a target stacking height involves selecting and arranging blocks based on their dimensions, while moving an object a specified distance along a track requires determining the corresponding motion from the track's geometry.

We formulate the manipulation process as sequential decision-making under partial observability:
\begin{equation}
\begin{aligned}
a_t &\sim \pi(\cdot \mid h_t,\mathcal{K},
\widehat{\mathbf{m}}_{\mathcal{K}}),\\
x_{t+1} &\sim P(\cdot \mid x_t,a_t),
\end{aligned}
\label{eq:metric_manipulation}
\end{equation}
where $\pi$ denotes the model's action policy, $h_t$ is the interaction history available at time $t$, $a_t$ is the selected action, and $P$ represents the environment dynamics. 
The resulting physical state should satisfy the specified metric constraints:
\begin{equation}
v_j^{\mathrm{achieved}} \approx v_j,
\quad j=1,\ldots,J,
\label{eq:metric_realization}
\end{equation}
where $v_j^{\mathrm{achieved}}$ denotes the achieved value of the physical quantity specified by $\tau_j$ and $\mu_j$, measured from the resulting scene state $x_T$ and, when necessary, the initial state $x_0$.

\subsection{Evaluation Protocols}
\label{sec:protocols}

To systematically evaluate embodied metric competence, \bench{} introduces two complementary protocols: \emph{Embodied Metric QA} and \emph{Metric-Constrained Execution}. The former evaluates models' ability to acquire and reason about environment metric information through embodied interaction, while the latter assesses their ability to realize numerical constraints through physical manipulation.

\paragraph{Embodied Metric QA.} For each task, we formulate questions targeting the task-relevant environment metric information $\mathbf{m}_{\mathcal{K}}$. The model starts from the original scene and can actively gather information through visual observation and physical interaction. We evaluate the accuracy of its inferred metric information $\widehat{\mathbf{m}}_{\mathcal{K}}$ using
\begin{equation}
S_{\mathrm{QA}} = \frac{100}{N}\sum_{i=1}^{N}\max\left(0,1-\frac{e_i^{\mathrm{QA}}}{T_i}\right),
\label{eq:qa_score}
\end{equation}
where $N$ is the number of queried quantities, $e_i^{\mathrm{QA}}$ denotes the error between the predicted and ground-truth values of quantity $i$, and $T_i$ is the corresponding error cutoff. The score is the unweighted mean across queried quantities. Missing or invalid answers receive zero credit.

\paragraph{Metric-Constrained Execution.} Given a metric instruction, the model must acquire relevant scene information and manipulate objects to satisfy $\mathcal{K}$. For continuous goals, we score each episode on a 0--100 scale:
\begin{equation}
S_{\mathrm{exec}} = 100V \min_{1\leq j\leq J}\max\left(0,1-\frac{e_j^{\mathrm{exec}}}{T_j}\right),
\label{eq:score}
\end{equation}
where $e_j^{\mathrm{exec}}\geq 0$ is the error between the achieved value $v_j^{\mathrm{achieved}}$ and target $v_j$, and $T_j>0$ is the zero-score cutoff. We multiply the lowest constraint score by the validity indicator
\begin{equation}
V = \prod_{\ell=1}^{L}\mathbf{1}[C_\ell(x_0,x_T;\mathcal{K})],
\label{eq:execution_validity}
\end{equation}
where $C_\ell$ is one of $L$ task-specific conditions on the initial and final states. Each indicator is one when its condition holds and zero otherwise, so any violation makes the execution score zero. For tasks without additional validity requirements, we set $V=1$.

Discrete selection tasks instead use $S_{\mathrm{exec}}=100V\mathbf{1}[\mathcal{C}_{\mathrm{sel}}]$, where $\mathcal{C}_{\mathrm{sel}}$ denotes successful completion of the selection objective: a valid, correct selection receives 100 points; otherwise, it receives zero.

\subsection{Framework Implementation}
\label{sec:framework}


We implement \bench{} in a configuration-driven framework built on Isaac Lab~\cite{mittal2025isaaclab}. Separate task, object-set, and scene configurations allow users to vary assets, layouts, and numerical goals. In addition, our asset pipeline can convert image-derived meshes into simulation-ready assets with specified dimensions and collision geometry to support physical interaction. Our framework supports six robot platforms (Franka Panda, UR5e, ARX-X5, PiPER, Airbot Play, and YAM) through a unified tool-call interface for specifying Cartesian end-effector targets and gripper openings, with motion planning handled by cuRobo~\cite{sundaralingam2023curobo}.


%% file: sec/4_experiments.tex
\section{Experiments}
\label{sec:experiments}

We evaluate nine VLMs spanning six model families:
GPT (GPT-6 Astra, GPT-6.1 Sol, GPT-6.1 Terra, and GPT-6 Luna)~\cite{openai2026gpt6astra,openai2026gpt61sol,openai2026gpt61terra,openai2026gpt6luna},
Claude (Opus 5.5)~\cite{anthropic2026opus55},
DeepSeek (V4.1 Flash)~\cite{deepseekai2026deepseekv41flash},
Qwen (3.8 Max)~\cite{qwen38},
Kimi (K3.1 Pro)~\cite{moonshot2026kimik31pro},
and Gemini (Gemini 4 Hydrogen)~\cite{google2026gemini4hydrogen}.
We collect 3,600 trajectories linking multimodal inputs, model responses, tool calls, executed actions, and final scores, including API-returned reasoning text. These trajectories will be released for reproducibility and behavioral analysis. Model configurations and evaluation settings are detailed in the Appendix.




\begin{table}[t]
\scriptsize
\caption{\textbf{RoboMetriX QA results by task category. }   The categories are geometric attribute selection (GAS), distance and displacement control (DDC), angular and rotational control (ARC), spatial placement and formation (SPF), and composite geometric manipulation (CGM). Scores range from 0 to 100; higher is better.}
\label{tab:robometrix-qa-20}
\centering
\begin{tabular*}{\columnwidth}{@{\extracolsep{\fill}}cV*{5}{c}Vc}
\toprule
\textbf{Model}
& \textbf{GAS}
& \textbf{DDC}
& \textbf{ARC}
& \textbf{SPF}
& \textbf{CGM}
& \textbf{Mean} \\
\midrule

\textbf{Astra} & 70.54 & 80.54 & 75.70 & 98.99 & 90.85 & 83.32 \\
\textbf{Sol} & 38.42 & 74.47 & 85.97 & 91.13 & 81.46 & 74.29 \\
\textbf{Terra} & 32.75 & 48.90 & 46.48 & 53.18 & 25.39 & 41.34 \\
\textbf{Luna} & 13.44 & 24.74 & 13.60 & 18.74 & 19.97 & 18.10 \\
\textbf{Opus} & 23.26 & 67.10 & 59.28 & 91.21 & 18.39 & 51.85 \\
\textbf{DeepSeek} & 10.28 & 40.13 & 19.97 & 39.68 & 15.35 & 25.08 \\
\textbf{Qwen} & 21.26 & 42.26 & 50.27 & 63.61 & 20.58 & 39.60 \\
\textbf{Kimi} & 20.33 & 51.00 & 48.45 & 51.92 & 30.10 & 40.36 \\
\textbf{Hydrogen} & 10.95 & 41.04 & 36.31 & 70.09 & 12.50 & 34.18 \\
\bottomrule
\end{tabular*}

\end{table}

\begin{table}[t]
\scriptsize
\caption{\textbf{RoboMetriX end-to-end metric-constrained manipulation results by task category.} The task categories and abbreviations are defined in Table 2. Scores range from 0 to 100; higher is better.}
\label{tab:robometrix-e2e-20}
\centering
\begin{tabular*}{\columnwidth}{@{\extracolsep{\fill}}cV*{5}{c}Vc}
\toprule
\textbf{Model}
& \textbf{GAS}
& \textbf{DDC}
& \textbf{ARC}
& \textbf{SPF}
& \textbf{CGM}
& \textbf{Mean} \\
\midrule

\textbf{Astra} & 30.00 & 68.45 & 61.77 & 58.75 & 46.98 & 53.19 \\
\textbf{Sol} & 27.50 & 41.23 & 21.74 & 31.26 & 39.28 & 32.20 \\
\textbf{Terra} & 22.50 & 23.71 & 15.65 & 7.28 & 17.93 & 17.41 \\
\textbf{Luna} & 7.50 & 12.22 & 1.29 & 2.37 & 3.82 & 5.44 \\
\textbf{Opus} & 25.00 & 21.81 & 9.81 & 1.27 & 14.20 & 14.42 \\
\textbf{DeepSeek} & 5.00 & 4.49 & 2.47 & 0.00 & 4.80 & 3.35 \\
\textbf{Qwen} & 10.00 & 6.04 & 2.64 & 2.52 & 0.00 & 4.24 \\
\textbf{Kimi} & 5.00 & 14.31 & 10.56 & 2.71 & 3.33 & 7.18 \\
\textbf{Hydrogen} & 7.50 & 13.53 & 18.37 & 3.72 & 0.86 & 8.80 \\
\bottomrule
\end{tabular*}

\end{table}

\subsection{How Well Can VLMs Perform Metric-Constrained Manipulation?}
\label{sec:metric-understanding-execution}

We evaluate current VLMs on \bench{} to assess their metric understanding and execution capabilities.
Table~\ref{tab:robometrix-qa-20} reports Embodied Metric QA scores, while Table~\ref{tab:robometrix-e2e-20} presents Metric-Constrained Execution scores.
Through these experimental results, we can obtain the following findings.

\begin{takeawaybox}
Most VLMs can estimate physical quantities to some extent, with seven of nine scoring above 30 in metric QA.
\end{takeawaybox}

Beyond Astra and Sol, five models achieve overall QA scores of 34.18--51.85, suggesting that metric estimation extends beyond the strongest models. Astra leads overall with 83.32 and scores 98.99 in spatial placement and formation, while Sol leads angular and rotational control with 85.97. Both score lower on geometric attribute selection (70.54 and 38.42, respectively), indicating that estimating object attributes remains challenging even for leading models.

\begin{takeawaybox}
Manipulating objects to meet numerical goals remains challenging: five of nine VLMs score below 10 in execution.
\end{takeawaybox}

Five of nine models score below 10 overall in execution, indicating that most struggle with numerical manipulation goals. Astra and Sol stand out with scores of 53.19 and 32.20, respectively. Astra performs best in distance and displacement control (68.45) and angular and rotational control (61.77), but is weaker in composite geometric manipulation (46.98) and geometric attribute selection (30.00). These results show that execution remains challenging, even for the strongest model.

\begin{takeawaybox}
Promising metric reasoning does not necessarily translate into effective metric-constrained manipulation.
\end{takeawaybox}

Across all evaluated models, execution scores are lower than QA scores, revealing a gap between estimating physical quantities and achieving numerical manipulation goals. In geometric attribute selection, agents must use estimated attributes to choose and manipulate an object that meets the instruction. Astra scores 70.54 in QA but only 30.00 in execution, and no model exceeds 30.00 in execution. This illustrates the challenge of translating metric estimates into appropriate object choices and physical actions.

\subsection{How Do VLMs Estimate Metric Quantities through Interaction?}
\label{sec:interactive-measurement}



We analyze 3,600 interaction trajectories and associated model outputs to characterize how VLMs acquire metric quantities. Representative trajectories fall into three categories by measurement strategy: \textbf{Image-Change Measurement} infers quantities from pixel displacement or projection changes induced by known robot motion; \textbf{Visual Alignment Measurement} aligns target features with visual references through camera adjustments and uses the corresponding robot poses to infer quantities; and \textbf{Interactive Reference Measurement} establishes physical references through object manipulation or robot geometry. Our analysis yields the following findings.




\begin{takeawaybox}
VLMs can recover absolute scale by relating motion-induced image changes to known camera displacements.
\end{takeawaybox}
Our trajectory analysis shows that VLMs use camera motion to estimate physical quantities ambiguous in a single view. They combine known camera displacements with changes in feature positions or projected object sizes, using lateral pixel shifts to estimate length and vertical magnification changes to infer depth. We term this use of robot motion as a metric reference \textbf{Image-Change Measurement}.

\begin{figure}[t]
    \centering
    \includegraphics[width=\columnwidth]{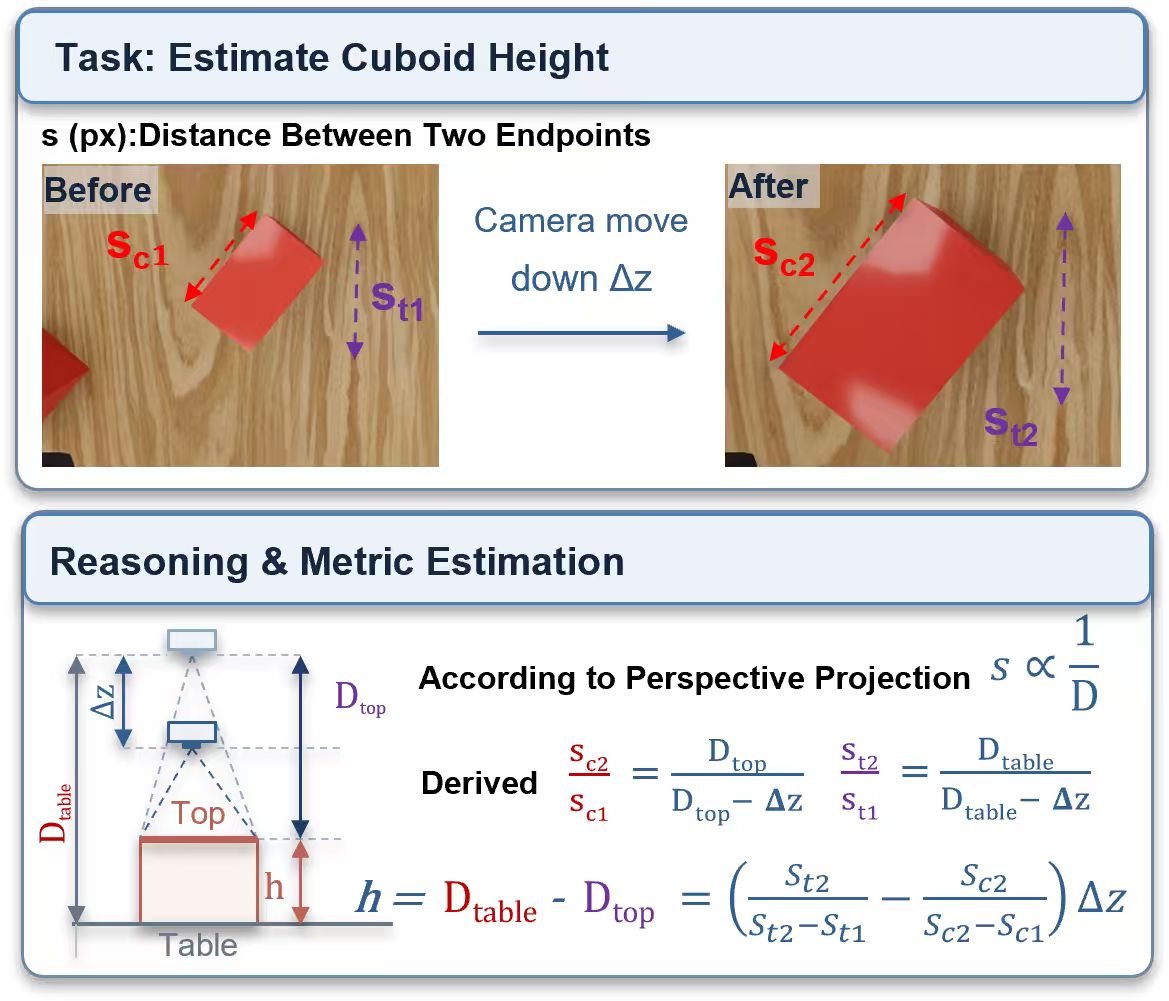}
    \caption{\textbf{Cuboid height estimation through image-change measurement.} The model lowers the camera by a known displacement $\Delta z$ and compares the projected spans of fixed features on the cuboid's top face ($s_{c1},s_{c2}$) and the table ($s_{t1},s_{t2}$). The two magnification ratios yield estimates of the initial camera-to-top-face and camera-to-table distances, whose difference gives the cuboid's height.}
    \label{fig:depth-estimation}
\end{figure}

An example is observed in \textit{Cuboid Height Estimation}, where the model needs to estimate the height of a cuboid resting on a table.
As shown in Fig.~\ref{fig:depth-estimation}, the model lowers the wrist-mounted camera by a known displacement $\Delta z$ while maintaining an approximately downward-facing, fixed orientation.
Across the two observations, it measures the projected distance between corresponding endpoints on the cuboid's top face, denoted by $s_{c1}$ and $s_{c2}$, and between a separate pair of fixed reference points on the table, denoted by $s_{t1}$ and $s_{t2}$.
The model uses the magnification of these two spans to estimate the initial camera-to-top-face and camera-to-table distances, then obtains the cuboid's height from their difference.

Under perspective projection, with fixed camera intrinsics and both observed planes approximately parallel to the image plane, the projected span of a fixed feature is inversely proportional to its optical-axis depth.
The model relates the observed magnification ratios to the known camera displacement:
\begin{equation}
    \frac{s_{c2}}{s_{c1}}
    = \frac{D_{\mathrm{top}}}{D_{\mathrm{top}}-\Delta z},
    \qquad
    \frac{s_{t2}}{s_{t1}}
    = \frac{D_{\mathrm{table}}}{D_{\mathrm{table}}-\Delta z},
    \label{eq:image-change-depth}
\end{equation}
where $D_{\mathrm{top}}$ and $D_{\mathrm{table}}$ are measured from the same initial camera position.
Solving for these distances and taking their difference gives
\begin{equation}
    \begin{aligned}
        h &= D_{\mathrm{table}}-D_{\mathrm{top}} \\
          &= \Delta z
          \left(
          \frac{s_{t2}}{s_{t2}-s_{t1}}
          -
          \frac{s_{c2}}{s_{c2}-s_{c1}}
          \right).
    \end{aligned}
    \label{eq:image-change-height}
\end{equation}
This procedure allows the model to estimate the cuboid's height without knowing the physical lengths of either reference span.
Instead, the known camera displacement supplies the metric reference, while the relative magnification of the two spans determines their respective depths.

A related strategy appears in \textit{Screwdriver Length Selection}, shown in Fig.~\ref{fig:appendix-a-length-selection} in Appendix~\ref{app:interaction-trajectories}.
The model translates the camera horizontally by a known distance and observes the resulting displacement of a screwdriver feature in the image.
It uses this correspondence to establish a local pixel-to-length scale and estimate the screwdriver's physical length.
Together, these examples show how VLMs use known robot motion to obtain metric references from changes in visual observations.


\begin{takeawaybox}
VLMs can estimate physical geometry through visual alignment and pose-based calculation.
\end{takeawaybox}
Our trajectory analysis shows that VLMs establish visually verifiable alignment conditions to estimate physical quantities.
They actively adjust the camera position or orientation until target features coincide with a chosen image location or reference direction, then use the corresponding robot poses to calculate distances or angles.
In these trajectories, visual observations indicate when alignment is achieved, while robot-state feedback provides the metric quantities needed for calculation.
We refer to this strategy as \textbf{Visual Alignment Measurement}

\begin{figure}[t]
    \centering
    \includegraphics[width=\columnwidth]{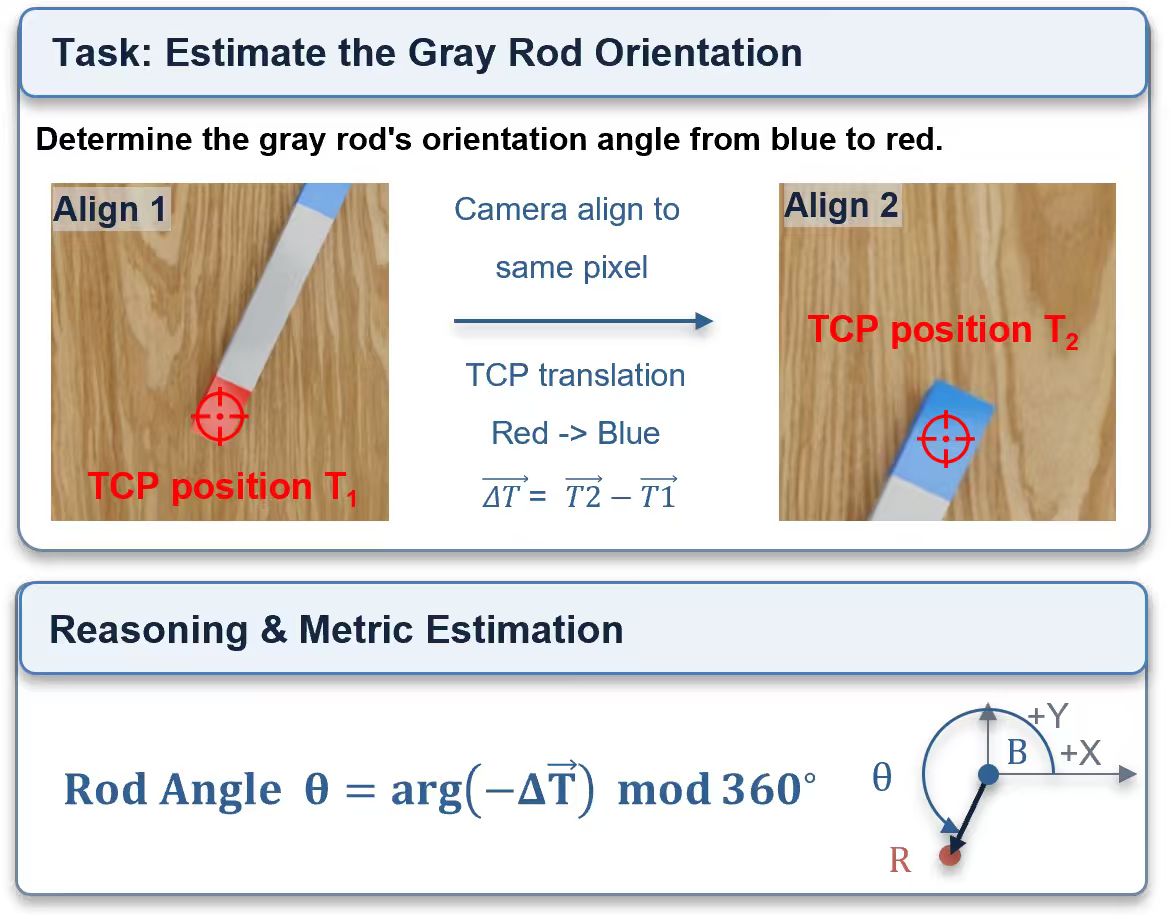}
    \caption{\textbf{Rod orientation estimation through visual alignment.} The model aligns the red and blue endpoints with the same image reference pixel in succession, recording TCP positions $\mathbf{T}_1$ and $\mathbf{T}_2$ while maintaining approximately constant camera height and orientation. The planar displacement $(\mathbf{T}_2-\mathbf{T}_1)_{XY}$ approximates the red-to-blue endpoint vector. Reversing this vector gives the blue-to-red direction required for orientation estimation.}
    \label{fig:endpoint-angle}
\end{figure}

An example is observed in \textit{Rod Orientation Estimation}, where the model needs to determine the gray rod's blue-to-red orientation in the world $XY$ plane.
As shown in Fig.~\ref{fig:endpoint-angle}, the model first aligns the red endpoint with a chosen image reference pixel and records the corresponding tool center point (TCP) position, $\overrightarrow T_1$.
It then moves the wrist-mounted camera laterally, keeping its height and orientation approximately fixed, until the blue endpoint aligns with the same reference pixel, and records $\overrightarrow T_2$.

Because the camera maintains a fixed orientation relative to the TCP, its displacement matches the TCP displacement.
With both endpoints at the same height and aligned to the same image pixel, the two observations establish approximately equal camera-to-endpoint offsets.
Their difference therefore cancels this common offset, allowing the planar TCP displacement to approximate the red-to-blue endpoint vector:
\begin{equation}
    \Delta\overrightarrow T
    = \overrightarrow T_2-\overrightarrow T_1
    \label{eq:alignment-displacement}
\end{equation}

Since the task requires the opposite direction, the model uses $-\Delta\overrightarrow T $ to compute
\begin{equation}
    \theta
    = \operatorname{arg}(-\Delta\overrightarrow T) \bmod 360^\circ,
    \label{eq:visual-alignment-angle}
\end{equation}
where $\operatorname{arg}$ is expressed in degrees.
This example shows how the model establishes a repeatable visual alignment condition and uses robot-state differences to recover world-frame orientation, rather than directly interpreting the rod's projected image angle.

Related behaviors appear in rod angle placement, signed board overhang estimation, and arc-track geometry estimation.
These trajectories extend the strategy to reference-axis alignment and geometric localization.
In cases with approximately symmetric observation offsets, the model also realigns the camera and averages the corresponding TCP positions to reduce localization bias.
Together, these examples demonstrate how VLMs establish visually verifiable measurement conditions and combine them with robot poses to estimate physical geometry.

\begin{takeawaybox}
VLMs can autonomously establish measurement references when direct visual estimation is unreliable.
\end{takeawaybox}
Our trajectory analysis shows that VLMs actively establish measurement references when existing visual observations do not support reliable metric estimation.
By introducing robot-based references or reconfiguring objects, they connect unknown physical quantities to known robot geometry or state feedback.
We term this strategy \textbf{Interactive Reference Measurement}.

\begin{figure}[t]
    \centering
    \includegraphics[width=\columnwidth]{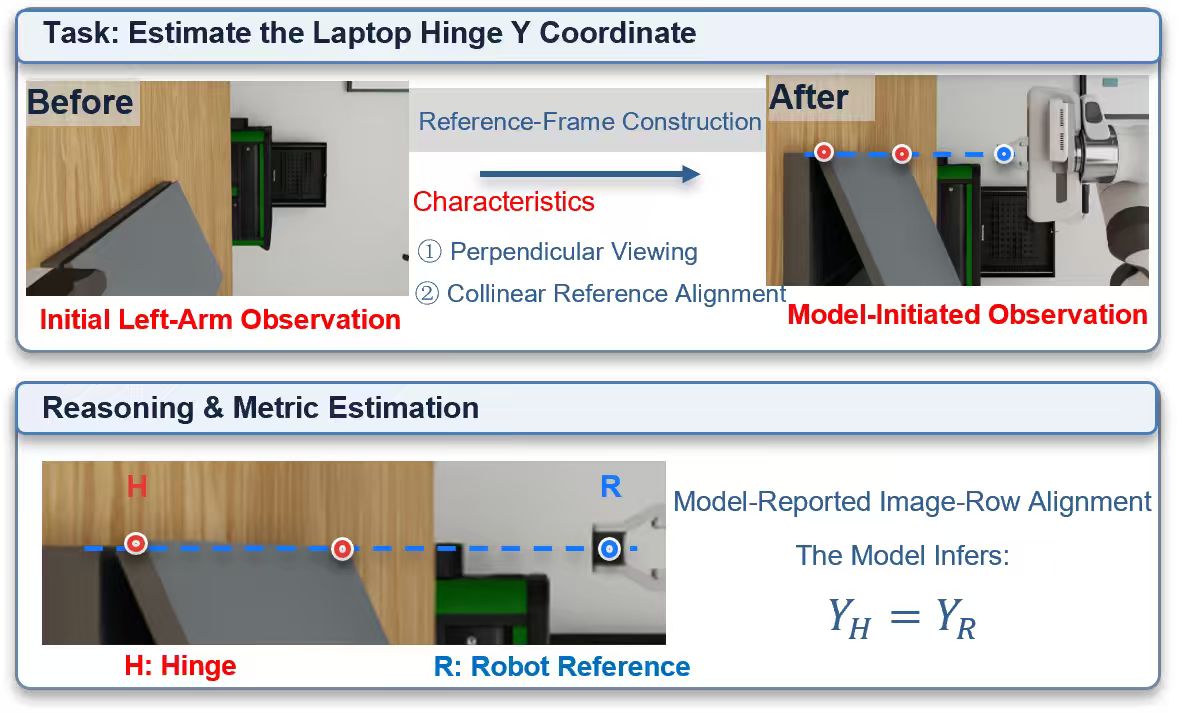}
    \caption{\textbf{Laptop hinge localization through interactive reference measurement.} The model identifies direct localization as unreliable because of the viewing geometry and camera--TCP offset. It then uses the left-wrist camera to observe both the hinge points $H$ and a reference point $R$ provided by the right end effector. After adjusting the reference position, the model reports approximate image-row alignment and uses the known $Y_R$ to estimate $Y_H$.}
    \label{fig:bimanual-reference}
\end{figure}

An example is observed in \textit{Laptop Hinge Localization}, where the model must estimate the hinge's world-frame $Y$ coordinate.
As shown in Fig.~\ref{fig:bimanual-reference}, the model recognizes that camera tilt and the camera--TCP offset make direct localization from the initial wrist view unreliable.
It therefore establishes a reference-assisted observation setup through coordinated use of both arms.
The left-wrist camera provides a shared view of the hinge and the right end effector, which serves as a visible reference point $R$ with a known world-frame coordinate.

Within this setup, the model uses visual alignment to relate the hinge points $H$ to the robot reference.
Once it judges that $H$ and $R$ lie approximately on the same image row, it adopts the reference coordinate as an estimate of the hinge coordinate, $Y_H \approx Y_R$.
This inference uses image-row alignment as an approximate criterion under the selected viewing geometry.
The measurement procedure thus consists of identifying an unreliable observation, introducing a known spatial reference, establishing visual alignment, and reading the corresponding coordinate from robot-state feedback.
This example illustrates how VLMs can actively construct measurement conditions that connect visual observations to physical quantities.

A related behavior appears in \textit{Block Height Estimation}.
The model rotates a block by approximately $90^\circ$, making its original height accessible as a span that can be measured using the gripper.
Both examples show that VLMs can modify the measurement setup to connect a target quantity with known robot geometry or state feedback.
They suggest that embodied metric reasoning includes recognizing when an observation is insufficient, selecting an alternative measurement procedure, and physically establishing the conditions needed to apply it.

\subsection{Why Do VLMs Still Struggle with Metric-Constrained Manipulation?}
\label{sec:failure-analysis}

\begin{takeawaybox}
Weaker models struggle with metric estimation. Stronger models can estimate physical quantities, but often fail to use this ability effectively during manipulation.
\end{takeawaybox}

\begin{figure}[t]
    \centering
    \includegraphics[width=0.88\columnwidth]{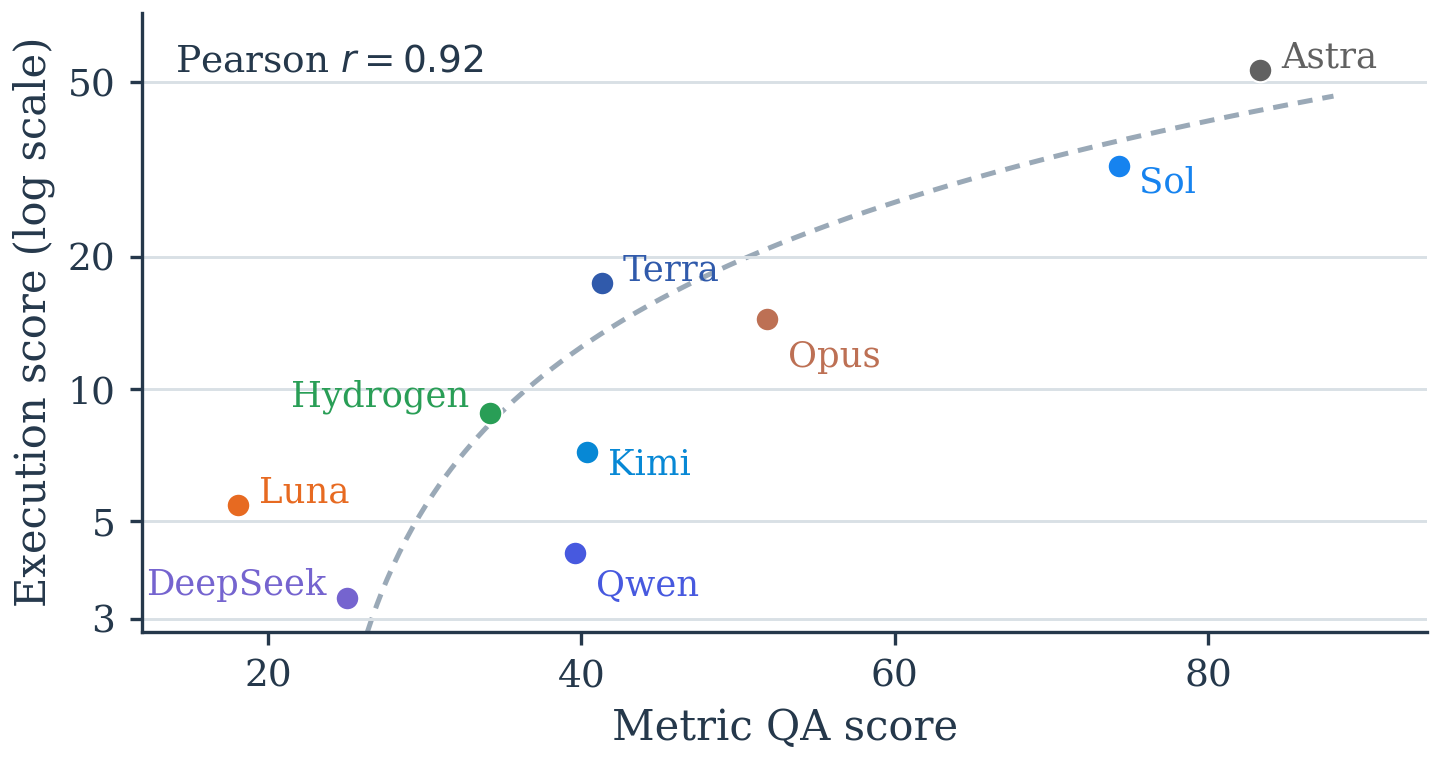}
    \caption{\textbf{Metric QA and execution across models.} The execution axis uses a logarithmic scale; the dashed line is the least-squares fit to the original scores.}
    \label{fig:qa-execution-correlation}
\end{figure}

Across nine VLMs, metric QA and execution scores are strongly correlated (Fig.~\ref{fig:qa-execution-correlation}; Pearson $r=0.92$, Spearman $r=0.87$). Weaker models such as Luna and DeepSeek obtain low QA scores, indicating difficulty estimating task-relevant physical quantities. Without reliable estimates, determining which object or action satisfies a numerical constraint becomes challenging.

Stronger models also struggle to use metric information during execution. Consider a task that asks Astra to select and place the screwdriver matching a requested length. On ten matched layouts, selecting the screwdriver whose QA length estimate is closest to the requested length yields the correct choice every time, yet independent execution succeeds in only 2/10 layouts. We find that, when asked to perform the manipulation, Astra often overlooks the intermediate estimation and measurement needed for selection: even when it adjusts its viewpoint and calibrates scale, it may choose a screwdriver without systematically measuring and comparing all five candidates.

\begin{takeawaybox}
Explicitly asking models to measure and estimate physical quantities substantially improves metric-constrained execution.
\end{takeawaybox}

To test this explanation, we add a prompt instructing Astra to measure the lengths of all five screwdrivers and compare them with the requested length before grasping. We compare the original and guided instructions on 40 new matched layouts, keeping the model, tools, initial states, and execution limits unchanged.

Guidance raises execution success from 22.5\% to 62.5\%, while wrong-object placements fall from 8/40 to 1/40. Before grasping, 37/40 guided trajectories report length estimates for all five candidates, compared with none under the original instruction. These results suggest that explicitly prompting measurement and comparison helps Astra use metric information to select the target, improving success on the physical task.

However, guidance does not eliminate failures: Astra still fails in 15/40 episodes. In one trajectory, an inaccurate length estimate leads to the wrong choice; in another, Astra selects the correct screwdriver but fails to place it fully inside the box. Reliable execution therefore also depends on measurement accuracy and physical manipulation. Full protocols are provided in Appendix~\ref{app:measurement-intervention}.

%% file: sec/5_conclusion.tex
\section{Conclusion}
\label{sec:conclusion}


We introduce RoboMetriX, pairing Embodied Metric QA with Metric-Constrained Execution under varying numerical goals. Evaluation of nine VLMs reveals promising metric understanding but limited manipulation performance. Analysis of their measurement strategies and failures highlights challenges in acquiring and applying metric information for reliable manipulation.

%% file: sec/6_llm_usage.tex
\section*{LLM Usage Statement}


We used generative AI tools to assist with translation, figure preparation, and literature search. We did not use them to develop the conceptual framework, formulate hypotheses, design experiments, analyze qualitative data. The authors reviewed AI-assisted figures, translations, and take responsibility for the final content.

%% file: sec/X_suppl.tex
\ifSubfilesClassLoaded{%
  \graphicspath{{../}}
  \setcounter{page}{12}
  \setcounter{equation}{12}
  \newcommand{\paperref}[2]{#2}
}{\newcommand{\paperref}[2]{\ref{#1}}}
\clearpage

\makeatletter
\@ifpackageloaded{lineno}{%
  \ifdefined\IfFormatAtLeastTF
    \IfFormatAtLeastTF{2025-06-01}{%
      \@ifpackagelater{lineno}{2026/03/08}{}{%
        \@ifpackagelater{lineno}{2026/02/16}{%
          \RemoveFromHook{build/column/before}[lineno]%
          \AddToHook{build/column/after}[lineno]{%
            \setbox\@outputbox\vbox to\ht\@outputbox{%
              \boxmaxdepth\@maxdepth
              \protected@write\@auxout{}{%
                \string\def\string\@LN@column{\if@firstcolumn1\else2\fi}}%
              \unvbox\@outputbox
            }%
          }%
        }{}%
      }%
    }{}%
  \fi
}{}%
\makeatother

\appendix
\counterwithin*{figure}{section}
\counterwithin*{table}{section}
\renewcommand{\thefigure}{\thesection\arabic{figure}}
\renewcommand{\thetable}{\thesection\arabic{table}}

\renewcommand{\dblfloatpagefraction}{.82}
\setlength{\dblfloatsep}{9pt plus 2pt minus 2pt}
\setlength{\dbltextfloatsep}{13pt plus 2pt minus 3pt}
\flushbottom
\advance\baselineskip by 0pt plus 2pt
\setlength{\textfloatsep}{12.5pt plus .2pt minus 2pt}

\twocolumn[{%
  \ifdefined\nolinenumbers\nolinenumbers\fi
  \section{Detailed Interaction Trajectories}
  \label{app:interaction-trajectories}
  \noindent\begin{minipage}{\textwidth}
  \captionsetup{type=table}
  \centering
  \small
  \caption{\textbf{Representative interaction trajectories.} Each row identifies the measurement strategy used in one of eight example tasks.}
  \label{tab:appendix-a-trajectories}
  \setlength{\tabcolsep}{5pt}
  \renewcommand{\arraystretch}{1.16}
  \begin{tabular}{@{} >{\raggedright\arraybackslash}p{.044\textwidth}
                      >{\raggedright\arraybackslash}p{.55\textwidth}
                      >{\raggedright\arraybackslash}p{\dimexpr.406\textwidth-4\tabcolsep\relax} @{}}
  \toprule
  \textbf{No.} & \textbf{Task} & \textbf{Measurement Strategy} \\
  \midrule
  A.1 & Screwdriver Length Selection & Image-Change Measurement \\
  A.2 & Set the Yellow Rod $\theta$ Clockwise from the Gray Rod & Visual Alignment Measurement \\
  A.3 & Estimate Signed Board Overhang & Visual Alignment Measurement \\
  A.4 & Estimate the Rail Path's XY Center and Radius & Visual Alignment Measurement \\
  A.5 & Block Height Estimation & Interactive Reference Measurement \\
  A.6 & Estimate Cuboid Height & Image-Change Measurement \\
  A.7 & Estimate the Gray Rod Orientation & Visual Alignment Measurement \\
  A.8 & Estimate the Laptop Hinge Y Coordinate & Interactive Reference Measurement \\
  \bottomrule
  \end{tabular}
  \end{minipage}\par
  \vspace{8pt}
}]
\suppressfloats[t]

We analyze 3,600 interaction trajectories to characterize how models acquire metric information through embodied interaction and identify three recurring measurement strategies. Section~\paperref{sec:interactive-measurement}{4.2} identifies these strategies as follows. \textbf{Image-Change Measurement} infers physical quantities from pixel displacements or projection changes induced by known robot motion. \textbf{Visual Alignment Measurement} uses repeatable image alignment to determine when to read the robot pose, such as when a rod is \mbox{parallel} to the image vertical or an endpoint reaches a chosen pixel. \textbf{Interactive Reference Measurement} establishes a physical reference through interaction.

To make these strategies concrete, we provide representative cases together with their interaction trajectories and analyses. Table~\ref{tab:appendix-a-trajectories} lists eight representative tasks. The following subsections analyze their measurement procedures in the order listed in the table. Figure~\ref{fig:appendix-trajectory-overview} shows a sequence of observations from one trajectory for each task.

\begingroup
\setlength{\abovedisplayskip}{5pt plus 1pt}
\setlength{\belowdisplayskip}{3pt plus .35pt}
\setlength{\belowdisplayshortskip}{2pt plus .35pt}

\subsection{Screwdriver Length Selection}
\begin{figure}[t]
\centering
\includegraphics[viewport=0 0 1655 1280,clip,width=\linewidth]{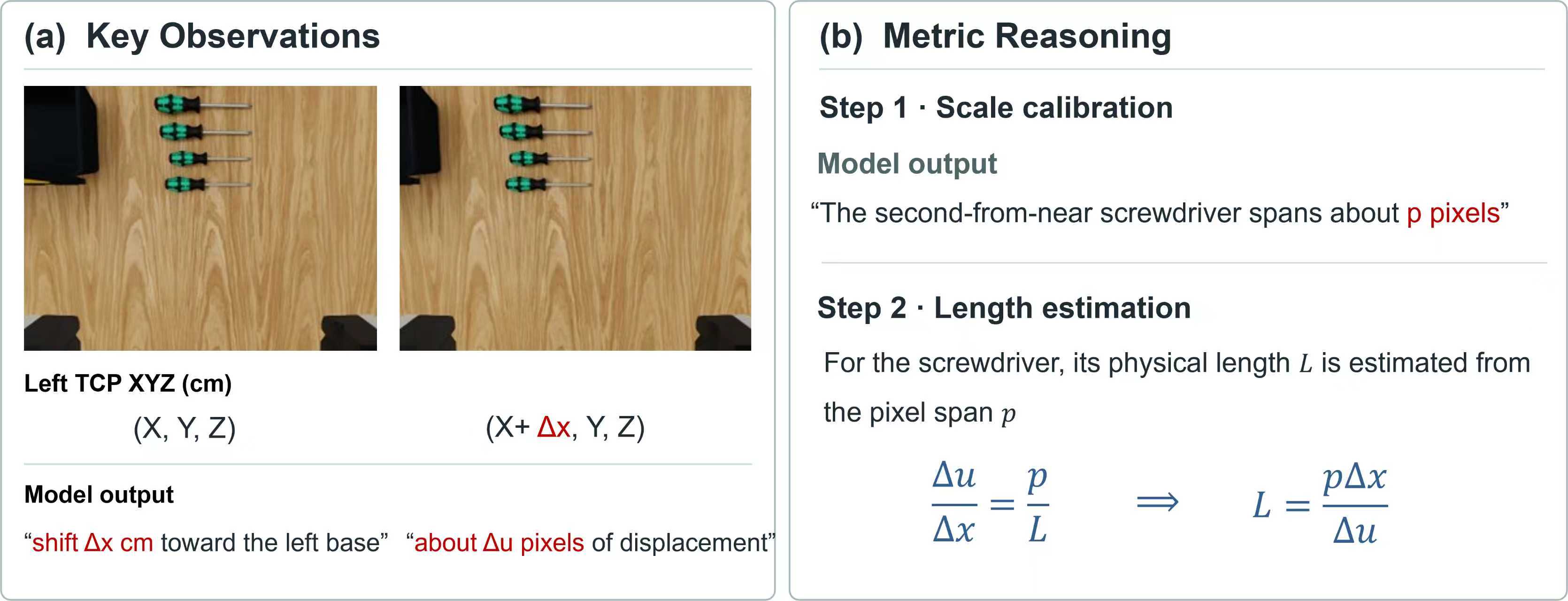}\par
\vspace{3pt}%
\includegraphics[viewport=1678 0 3340 1280,clip,width=\linewidth]{figures/A1.jpg}\par
\caption{\textbf{Estimating screwdriver length from camera motion.} (a) Wrist-camera views before and after a known lateral translation. (b) The model uses the resulting image displacement to convert the candidate screwdriver's pixel span into a physical length.}
\label{fig:appendix-a-length-selection}
\end{figure}
\noindent
In Fig.~\ref{fig:appendix-a-length-selection}(a), the model moves the left wrist camera along the $X$ axis while keeping its height fixed. A stationary screwdriver feature shifts by $\Delta u$ pixels between the two views. The known TCP displacement $\Delta x$ and the observed image displacement $\Delta u$ define a local scale of $\Delta x/\Delta u$ centimetres per pixel.

The model then estimates the image span $p$ from the handle to the tip of the second screwdriver from the near side of the table (Fig.~\ref{fig:appendix-a-length-selection}(b)). Applying the calibrated scale gives
\begin{equation}
    L = p\,\frac{\Delta x}{\Delta u}.
    \label{eq:appendix-screwdriver-length}
\end{equation}

\subsection{Set the Yellow Rod \texorpdfstring{$\theta$}{θ} Clockwise from Gray Rod}
\begin{figure}[t]
\centering
\includegraphics[viewport=0 0 1655 1280,clip,width=.99\linewidth]{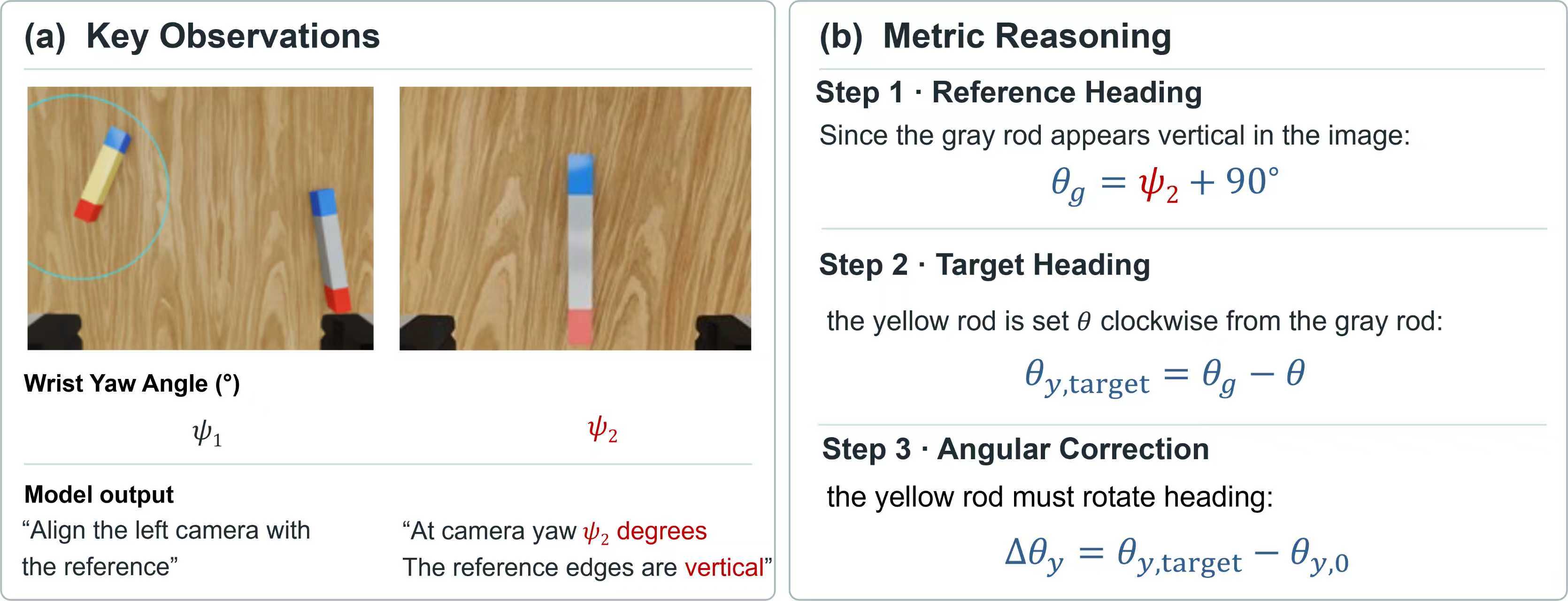}\par
\vspace{3pt}%
\includegraphics[viewport=1678 0 3340 1280,clip,width=.99\linewidth]{figures/A2.jpg}\par
\caption{\textbf{Setting the yellow rod's heading relative to the gray rod.} (a) The model adjusts the wrist-camera yaw to align the gray rod with the image vertical. (b) It uses the yaw at alignment to infer the gray rod's heading, subtracts the requested clockwise angle $\theta$, and computes the rotation needed to reach the yellow rod's target heading.}
\label{fig:appendix-a-rod-angle}
\end{figure}
\noindent
In Fig.~\ref{fig:appendix-a-rod-angle}(a), the model adjusts the wrist-camera yaw from $\psi_1$ to $\psi_2$ to align the gray rod's long edges with the image vertical. At alignment it reads $\psi_2$, with the blue end above the red end. Under the camera yaw convention shown, this blue-to-red direction has world-frame heading $\psi_2+90^\circ$.

The target world-frame heading of the yellow rod is
\begin{equation}
    \theta_g = \psi_2 + 90^\circ,
    \qquad
    \theta_{y,\mathrm{target}} = \theta_g - \theta.
    \label{eq:appendix-rod-target-heading}
\end{equation}
Subtracting the yellow rod's initial heading $\theta_{y,0}$ gives
\begin{equation}
    \Delta\theta_y = \theta_{y,\mathrm{target}} - \theta_{y,0}.
    \label{eq:appendix-rod-yaw-correction}
\end{equation}

\subsection{Estimate Signed Board Overhang}
\begin{figure}[t]
\centering
\includegraphics[viewport=0 0 1655 1280,clip,width=\linewidth]{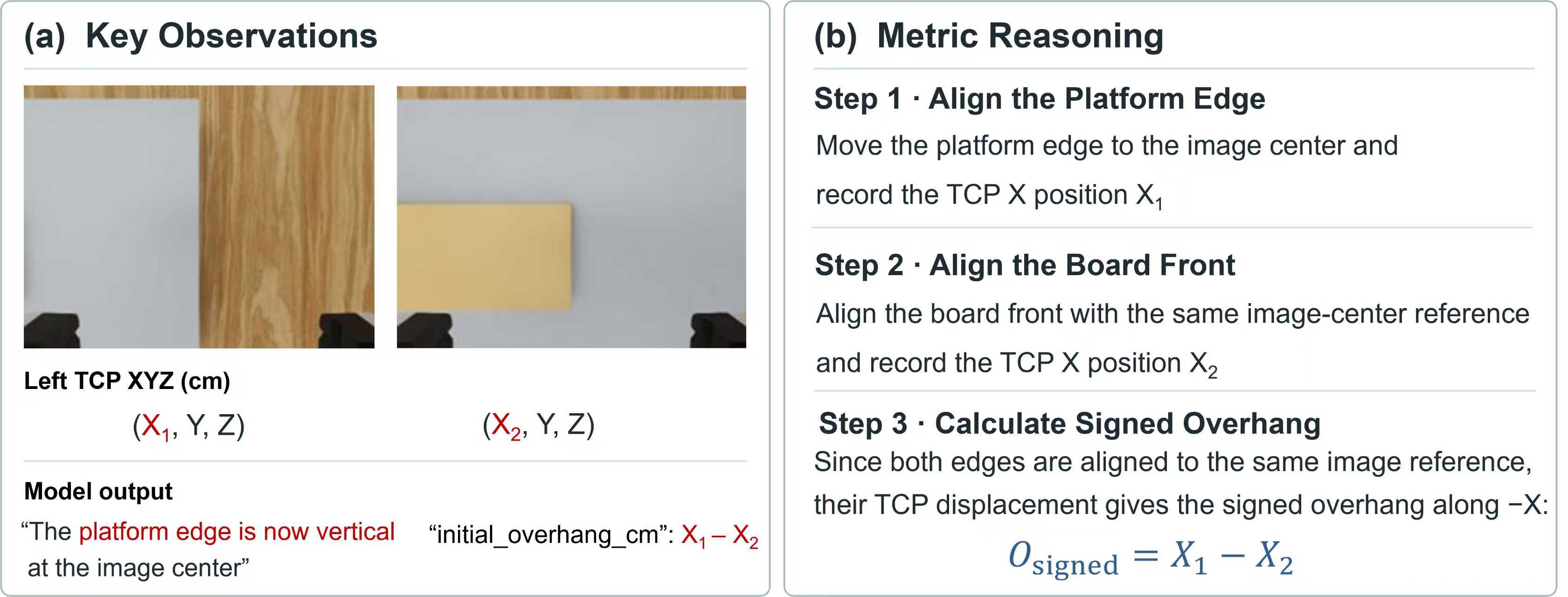}\par
\vspace{3pt}%
\includegraphics[viewport=1678 0 3340 1280,clip,width=\linewidth]{figures/A5.jpg}\par
\caption{\textbf{Estimating signed board overhang by visual alignment.} (a) The model aligns the platform edge and then the board front with the same image centerline, recording the TCP $X$ coordinate at each alignment. (b) The corresponding TCP coordinates give the overhang along $-X$.}
\label{fig:appendix-a-board-overhang}
\end{figure}
\noindent
In Fig.~\ref{fig:appendix-a-board-overhang}(a), the model moves the left wrist camera until the platform edge lies on the vertical centerline of the image and records $X_1$. It then translates the camera along $X$ until the board's front edge lies on the same centerline and records $X_2$. The signed overhang is
\begin{equation}
    O_{\mathrm{signed}} = X_1-X_2.
    \label{eq:appendix-board-overhang}
\end{equation}
A positive value means the board extends beyond the platform edge, zero means the edges are flush, and a negative value means the board front lies inside the platform boundary.

\subsection{Estimate the Rail Path's XY Center and Radius}
\begin{figure}[t]
\centering
\includegraphics[viewport=0 89 1537 1280,clip,width=\linewidth]{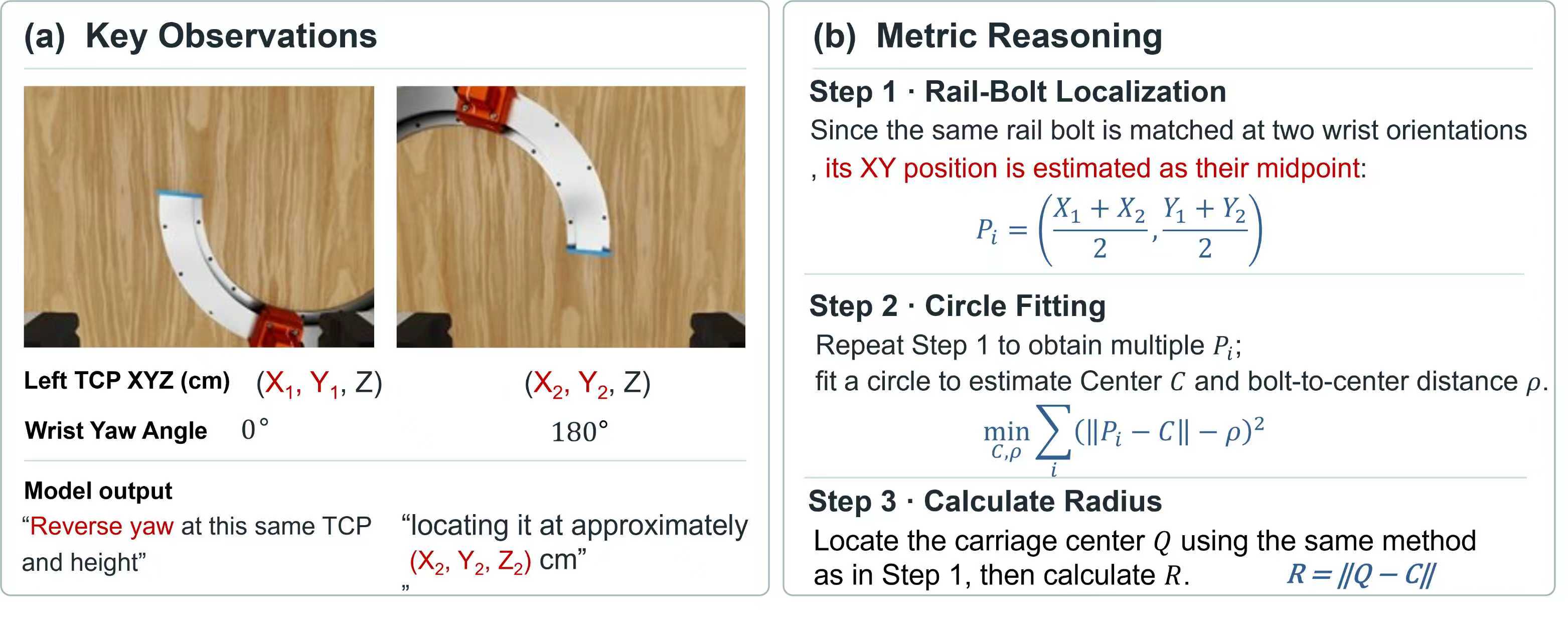}\par
\vspace{3pt}%
\includegraphics[viewport=1558 89 3104 1280,clip,width=\linewidth]{figures/A3.jpg}\par
\caption{\textbf{Estimating the rail path's center and radius.} (a) The model brings the same rail bolt back to the same image location after reversing the wrist yaw and records the TCP position at each alignment. (b) It uses the midpoint of each pair to locate a bolt, fits a circle to the bolt positions, and measures the path radius from the fitted center to the carriage center.}
\label{fig:appendix-a-rail-circle}
\end{figure}
\noindent
In Fig.~\ref{fig:appendix-a-rail-circle}(a), the model aligns a rail bolt with an image reference, reverses the wrist yaw by $180^\circ$, and realigns the same bolt with that reference at the same TCP height. At alignment, the planar offsets from the bolt to the two TCP positions are approximately equal in magnitude and opposite in direction. The midpoint of the two TCP positions therefore estimates the bolt position:
\begin{equation}
    P_i = \left(\frac{X_1+X_2}{2},\,\frac{Y_1+Y_2}{2}\right).
    \label{eq:appendix-rail-bolt-position}
\end{equation}
Repeating this measurement for multiple bolts yields points $P_i$ along the rail. The model fits a circle with center $C$ and bolt-to-center distance $\rho$ by minimizing
\begin{equation}
    (C,\rho) = \arg\min_{C,\rho}\sum_i\left(\lVert P_i-C\rVert-\rho\right)^2.
    \label{eq:appendix-rail-circle-fit}
\end{equation}
It then localizes the carriage center $Q$ using the same procedure and computes
\begin{equation}
    R = \lVert Q-C\rVert.
    \label{eq:appendix-rail-path-radius}
\end{equation}

\subsection{Block Height Estimation}
\begin{figure}[t]
\centering
\includegraphics[viewport=0 0 1655 1280,clip,width=\linewidth]{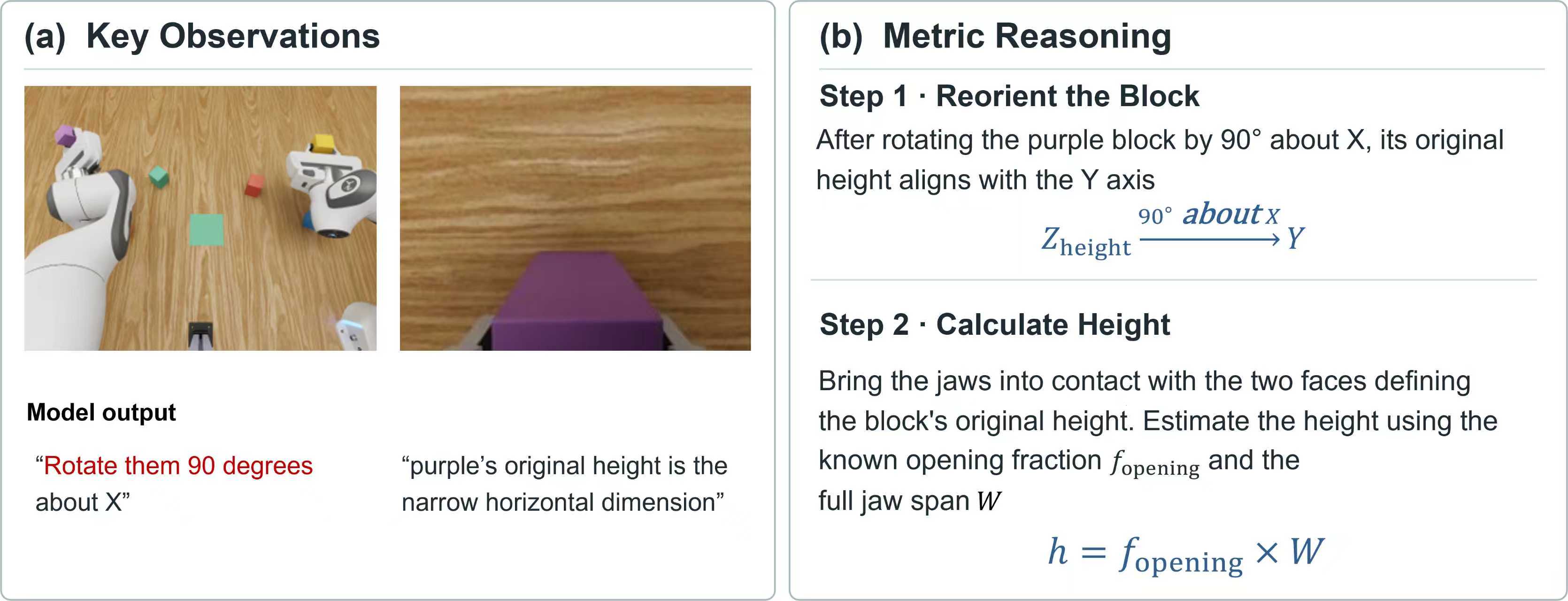}\par
\vspace{3pt}%
\includegraphics[viewport=1678 0 3340 1280,clip,width=\linewidth]{figures/A4.jpg}\par
\caption{\textbf{Establishing a reference for height measurement by reorienting the block.} (a) The robot turns the purple block onto its side to align its original height with the gripper's closing axis. (b) When the jaws touch the block's original top and bottom faces, their separation measures its height along that axis.}
\label{fig:appendix-a-block-height}
\end{figure}
\noindent
In Fig.~\ref{fig:appendix-a-block-height}(a), the robot rotates the purple block by approximately $90^\circ$ about the $X$ axis, bringing its original height direction from vertical to horizontal. It then closes the jaws along this direction until one jaw touches the original top face and the other touches the original bottom face. Through this interaction, the robot establishes a measurement axis along the gripper's closing direction. It converts the opening fraction $f_{\mathrm{opening}}$ at contact to a distance using the full jaw span $W$:
\begin{equation}
    h = f_{\mathrm{opening}} \times W.
    \label{eq:appendix-block-height}
\end{equation}

\subsection{Estimate Cuboid Height}
\begin{figure}[t]
\centering
\includegraphics[viewport=0 182 1418 1280,clip,width=\linewidth]{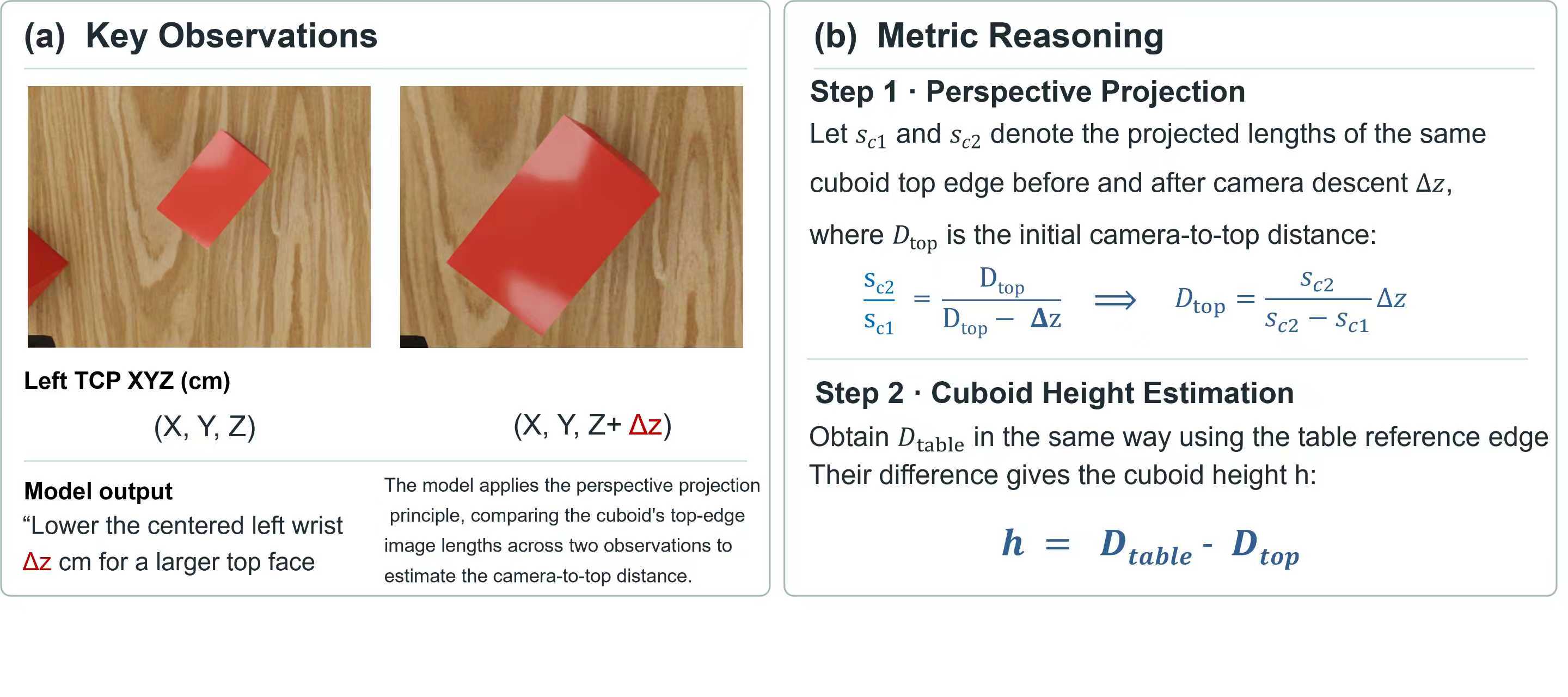}\par
\vspace{3pt}%
\includegraphics[viewport=1437 182 2863 1280,clip,width=\linewidth]{figures/A6.jpg}\par
\caption{\textbf{Cuboid height estimation through image-change measurement.} (a) The same cuboid edge appears longer in the wrist-camera image after the camera descends by $\Delta z$. (b) The model uses the magnification of features on the cuboid top and the table to estimate their distances from the camera. The difference gives the cuboid height.}
\label{fig:appendix-a-cuboid-height}
\end{figure}
\noindent
In Fig.~\ref{fig:appendix-a-cuboid-height}(a), the model lowers the wrist-mounted camera by a known displacement $\Delta z$ while keeping its orientation approximately fixed. It measures the same feature on the cuboid's top face before and after the motion, with projected spans $s_{c1}$ and $s_{c2}$. Under perspective projection,
\begin{equation}
    \frac{s_{c2}}{s_{c1}} = \frac{D_{\mathrm{top}}}{D_{\mathrm{top}}-\Delta z},
    \qquad D_{\mathrm{top}} = \Delta z\,\frac{s_{c2}}{s_{c2}-s_{c1}}.
    \label{eq:appendix-cuboid-top-distance}
\end{equation}
The model applies the same calculation to a reference edge on the table to estimate the initial camera-to-table distance $D_{\mathrm{table}}$. The difference between these distances gives the cuboid height:
\begin{equation}
    h = D_{\mathrm{table}}-D_{\mathrm{top}}.
    \label{eq:appendix-cuboid-height}
\end{equation}
This estimate uses the known camera displacement as the metric reference and does not require knowing the physical lengths of the observed features.

\subsection{Estimate the Gray Rod Orientation}
\begin{figure}[t]
\centering
\includegraphics[viewport=0 0 1655 1280,clip,width=\linewidth]{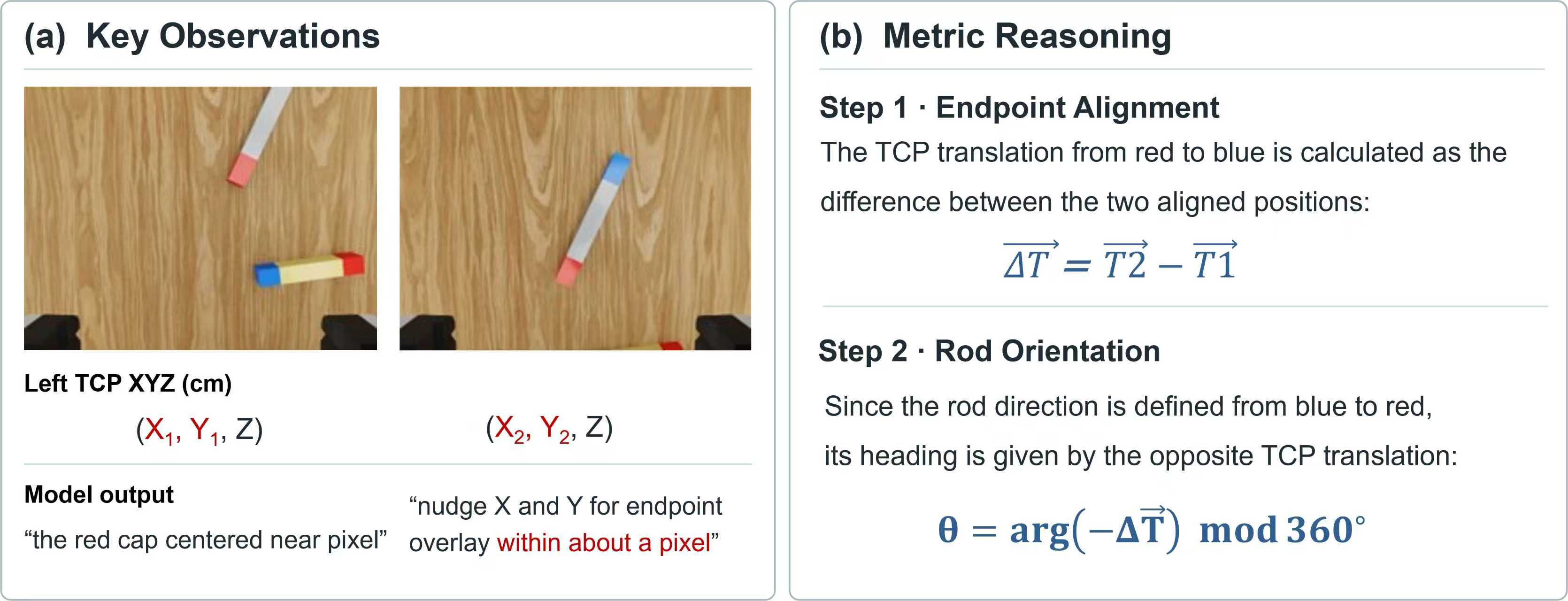}\par
\vspace{3pt}%
\includegraphics[viewport=1678 0 3340 1280,clip,width=\linewidth]{figures/A7.jpg}\par
\caption{\textbf{Rod orientation estimation through visual alignment.} (a) The model aligns the gray rod's red and blue endpoints with the same image pixel in succession and records the TCP position at each alignment. (b) It reverses the planar TCP displacement to compute the blue-to-red heading relative to $+X$.}
\label{fig:appendix-a-rod-orientation}
\end{figure}
\noindent
In Fig.~\ref{fig:appendix-a-rod-orientation}(a), the model aligns the red endpoint with a chosen image reference pixel and records the TCP position vector $\overrightarrow{T1}$ in the $XY$ plane. It then moves the wrist camera laterally, keeping its height and orientation approximately fixed, until the blue endpoint aligns with the same pixel and records $\overrightarrow{T2}$. The displacement vector from the first alignment to the second is
\begin{equation}
    \overrightarrow{\Delta T} = \overrightarrow{T2}-\overrightarrow{T1}.
    \label{eq:appendix-rod-endpoint-displacement}
\end{equation}
Because the task defines the rod direction from blue to red, the model computes
\begin{equation}
    \theta = \operatorname{arg}(-\overrightarrow{\Delta T}) \bmod 360^\circ.
    \label{eq:appendix-rod-orientation}
\end{equation}
Here, $\operatorname{arg}$ returns the planar vector's angle in degrees.

\subsection{Estimate the Laptop Hinge Y Coordinate}
\begin{figure}[t]
\centering
\newcommand{\hingestrip}[1]{\hbox{\includegraphics[viewport=#1,clip,width=\linewidth]{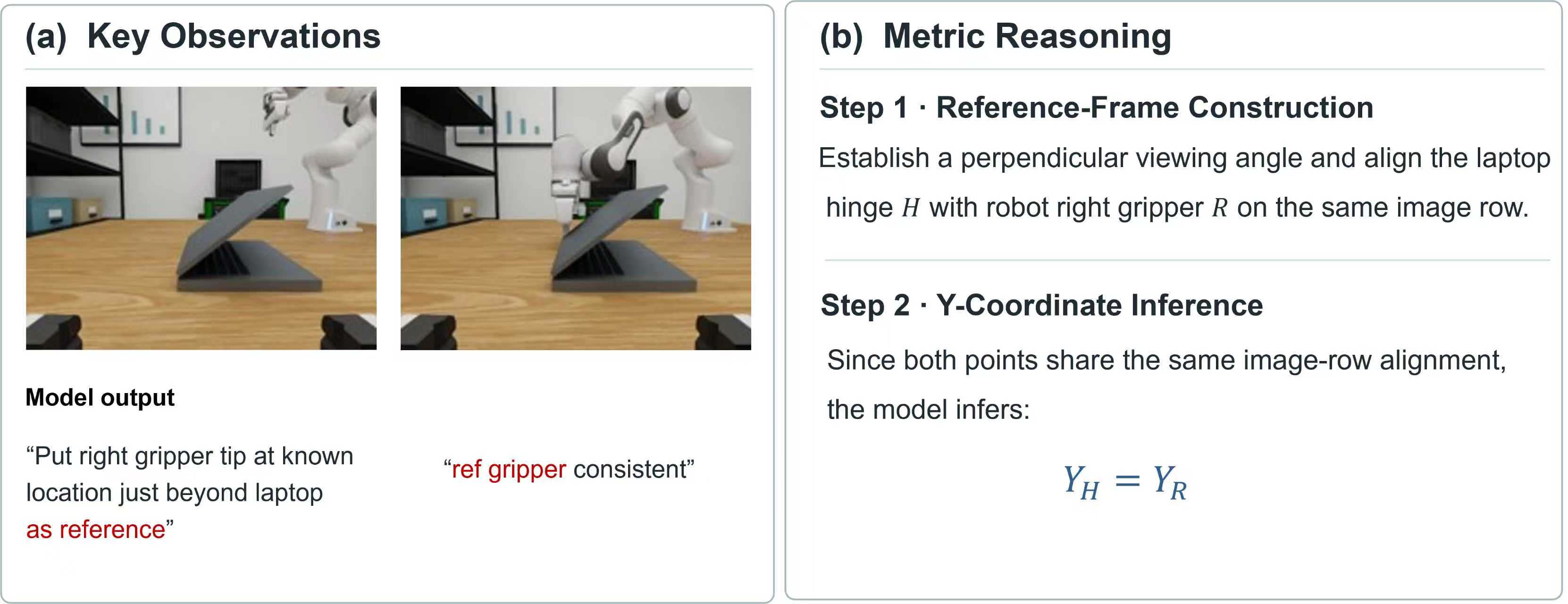}}}
\vbox{\offinterlineskip
  \hingestrip{0 118 1644 1274}%
  \hingestrip{0 0 1644 25}%
  \vskip 3pt
  \hingestrip{1660 183 3314 1280}%
  \hingestrip{1660 6 3314 31}%
}
\caption{\textbf{Laptop hinge localization through interactive reference measurement.} (a) The model introduces the right gripper tip as a visible reference with a known world-frame coordinate. (b) The model uses image-row alignment to estimate the hinge's $Y$ coordinate from the gripper position.}
\label{fig:appendix-a-laptop-hinge}
\end{figure}
\noindent
To locate the laptop hinge $H$, the model introduces a point with a known world-frame position into the left wrist camera's view. Camera tilt and the camera--TCP offset make direct localization from the initial view unreliable. The model moves the right gripper tip $R$ just beyond the laptop so that the tip and hinge are visible together. Robot-state feedback supplies the tip's world-frame coordinate $Y_R$.

The model adjusts the tip until it judges that the tip and hinge lie on approximately the same image row. Under the selected viewing geometry, it estimates
\begin{equation}
    Y_H \approx Y_R.
    \label{eq:appendix-hinge-coordinate}
\end{equation}
\endgroup

\begin{figure*}[p]
\centering
\includegraphics[width=.77\textwidth]{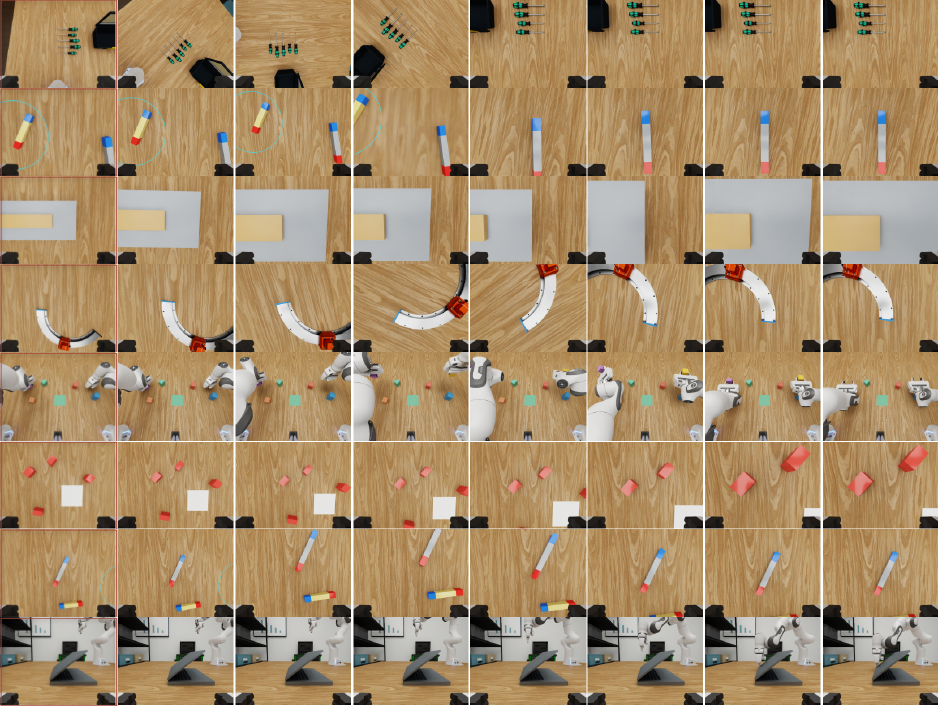}
\caption{\textbf{Interaction trajectories for the eight tasks.} Each row shows successive observations from one episode, ordered from left to right.}
\label{fig:appendix-trajectory-overview}
\end{figure*}

\section{Detailed Task Descriptions}
\label{app:tasks}

\begin{figure*}[p]
\centering
\includegraphics[width=.86\textwidth]{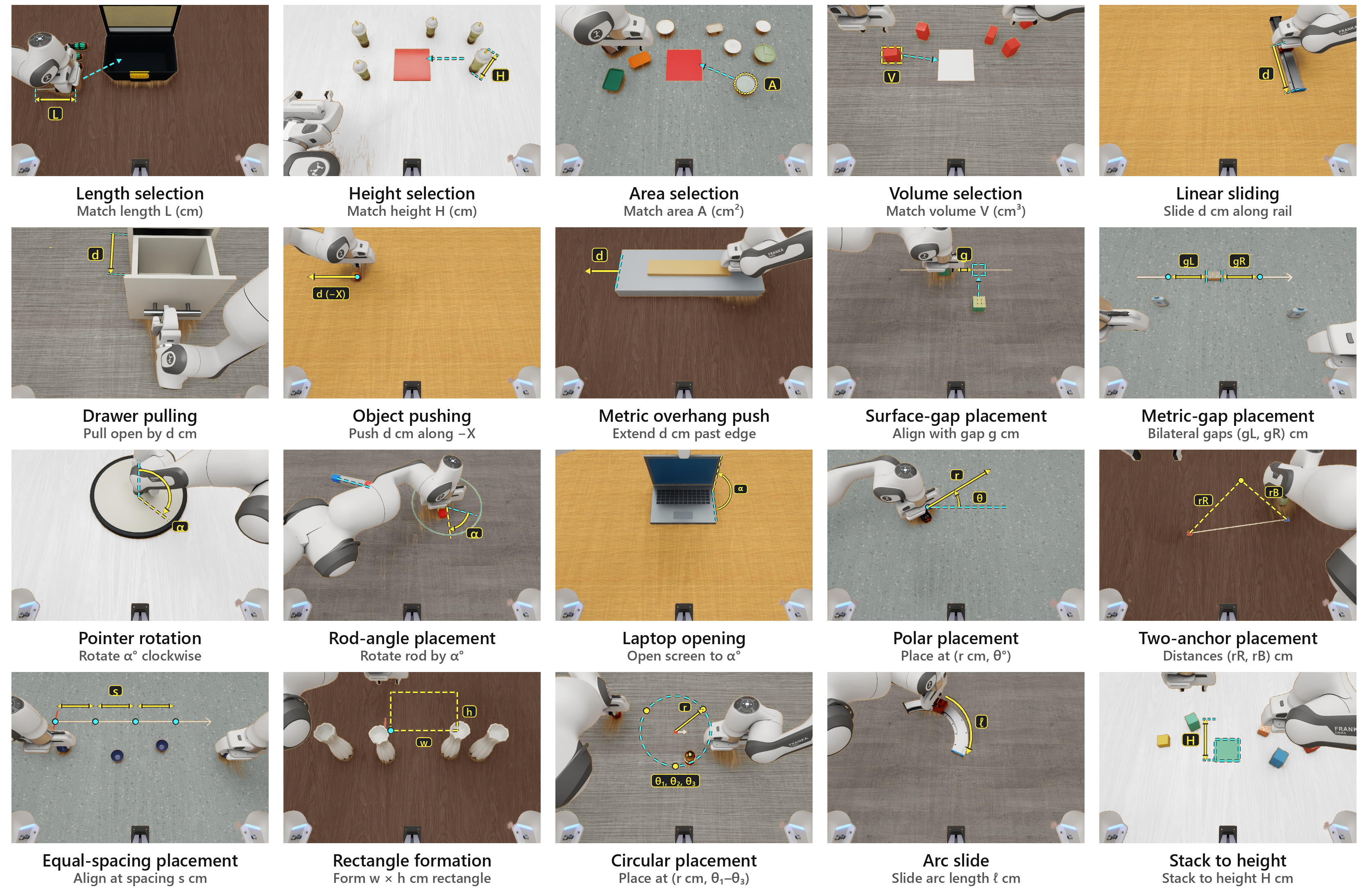}
\caption{\textbf{The 20 tasks in \bench{}.} Head-camera views show the objects and scene setup for each task. Yellow dashed lines and arrows indicate the instructed metric quantities, while blue dashed lines mark geometric references, paths, or target placement regions.}
\label{fig:task-overview}
\end{figure*}

\subsection{Task Categories}
\label{app:task-categories}
To systematically evaluate model capabilities across diverse metric constraints, we group the 20 tasks into the five categories reported in Tables~\paperref{tab:robometrix-qa-20}{2}--\paperref{tab:robometrix-e2e-20}{3}:
\begin{itemize}
    \item \emph{Geometric Attribute Selection (GAS).} Selecting the candidate object matching a specified length, area, or volume.
    \item \emph{Distance and Displacement Control (DDC).} Controlling linear displacement along an axis or separation between surfaces.
    \item \emph{Angular and Rotational Control (ARC).} Setting an angle relative to a fixed part or a reference direction.
    \item \emph{Spatial Placement and Formation (SPF).} Arranging one or more objects in a planar layout relative to tabletop references or to one another.
    \item \emph{Composite Geometric Manipulation (CGM).} Combining multiple geometric relations across curved paths or multi-object stacks.
\end{itemize}

\subsection{Detailed Description of Embodied Metric QA}
\label{app:qa-criteria}
Embodied Metric QA evaluates whether a model can acquire task-relevant physical quantities from the environment according to the instruction. For each task, the model can freely move the robotic arm, adjust camera viewpoints, and gather scene evidence through physical interaction before reporting its numerical estimates. Following the quantity types in Sec.~\paperref{sec:design}{3.2}, the QA queries span lengths, angles, areas, and volumes across tasks, evaluating the model's adaptability to diverse physical quantities.

\subsection{Detailed Description of Metric-Constrained Execution}
\label{app:exec-criteria}
Metric-Constrained Execution evaluates a model's end-to-end ability to perform manipulation under explicit metric constraints. In each episode, initial scene layouts, object placements, and numerical targets are randomly initialized to evaluate robustness across diverse scenes. During testing, the model follows the given instruction to infer any necessary scene quantities, complete the required manipulation, and signal completion, after which the final scene state is evaluated directly from the simulator. Table~\ref{tab:paired-task-catalog} summarizes the 20 tasks across the five categories for Embodied Metric QA and Metric-Constrained Execution.

\begin{table*}[p]
\caption{\textbf{Detailed descriptions of the 20 tasks in \bench{}.} Tasks are grouped into the five categories, listing the queried Embodied Metric QA quantities and target Metric-Constrained Execution outcomes for each task in the environment frame.}
\label{tab:paired-task-catalog}
\centering
\setlength{\tabcolsep}{5pt}
\renewcommand{\arraystretch}{1.14}
\footnotesize
\setlength{\aboverulesep}{.55ex}
\setlength{\belowrulesep}{.55ex}
\newcommand{\catalogcategory}[1]{\parbox[c]{.162\textwidth}{\centering\bfseries #1}}
\newenvironment{catalogrows}{%
  \begin{tabular}[c]{@{} >{\centering\arraybackslash}m{.165\textwidth}
                         >{\raggedright\arraybackslash}m{.248\textwidth}
                         >{\raggedright\arraybackslash}m{\dimexpr.425\textwidth-6\tabcolsep\relax} @{}}%
}{\end{tabular}}
\begin{tabular}{@{}cc@{}}
\toprule
\catalogcategory{Category} &
\begin{catalogrows}
  \textbf{Task} & {\centering\textbf{Embodied Metric QA}\par} &
  {\centering\textbf{Metric-Constrained Execution}\par} \\
\end{catalogrows} \\
\midrule
\catalogcategory{Geometric Attribute\\Selection (GAS)} &
\begin{catalogrows}
  Length selection & Tip-to-handle length of each of five screwdrivers. & Put the matching screwdriver fully inside the toolbox. Leave the others outside.\\
  \addlinespace[2pt]
  Height selection & Base-to-straw-tip height of each of five cups. & Place the matching cup upright with its top-view outline fully inside the red platform.\\
  \addlinespace[2pt]
  Area selection & Top-view outer area of each of ten plates or trays, including the rim. & Place the matching item inside the red region, opening upward. Leave the others outside.\\
  \addlinespace[2pt]
  Volume selection & Volume of each of five cuboids. & Place the matching cuboid fully inside the white region. Leave the others outside.\\
\end{catalogrows} \\
\midrule
\catalogcategory{Distance and\\Displacement\\Control (DDC)} &
\begin{catalogrows}
  Linear sliding & Rail unit vector toward the blue stop and initial 3D top-face center of the carriage. & Slide the carriage the requested distance toward the blue stop.\\
  \addlinespace[2pt]
  Drawer pulling & Outward unit direction of the drawer. & Pull the drawer the requested distance from its closed position.\\
  \addlinespace[2pt]
  Object pushing & Initial tabletop $XY$ center of the apple. & Push the apple along $-X$ by the requested center displacement without lifting it.\\
  \addlinespace[2pt]
  Metric overhang push & Initial signed extension of the board beyond the platform edge along $-X$. & Push the board along $-X$ until it overhangs by the requested length. Keep it flat and supported.\\
  \addlinespace[2pt]
  Surface-gap placement & Side lengths of both cubes and $Y$ coordinate of the white line. & Center both cubes on the line, upright, with the requested gap between their facing surfaces.\\
  \addlinespace[2pt]
  Metric-gap placement & Tabletop $XY$ center of the fixed block. & Place the bottles upright on their initial sides of the block, centered on the line, at the requested left and right clearances.\\
\end{catalogrows} \\
\midrule
\catalogcategory{Angular and\\Rotational\\Control (ARC)} &
\begin{catalogrows}
  Pointer rotation & Tabletop $XY$ center of the pointer pivot. & Rotate the pointer clockwise from the red zero mark by the requested angle.\\
  \addlinespace[2pt]
  Rod-angle placement & Heading of the fixed gray rod from blue tail to red head, measured counterclockwise from $+X$. & Place the yellow rod fully inside the circle at the requested clockwise angle relative to the gray rod.\\
  \addlinespace[2pt]
  Laptop opening & Hinge-center $Y$ coordinate and initial screen opening angle. & Open the screen to the requested angle relative to the base ($0^\circ$ when closed).\\
\end{catalogrows} \\
\midrule
\catalogcategory{Spatial Placement\\and Formation (SPF)} &
\begin{catalogrows}
  Polar placement & Tabletop $XY$ center of the red reference point. & Place the bottle upright at the given radius from the red point and bearing counterclockwise from $+X$.\\
  \addlinespace[2pt]
  Two-anchor placement & Tabletop $XY$ centers of the red and blue markers. & Place the bottle upright at both requested distances on the specified side of the directed red-to-blue line.\\
  \addlinespace[2pt]
  Equal-spacing placement & Tabletop $XY$ intersection of the red and white lines. & Center the first bowl at the intersection. Space all four upright bowls evenly along the arrow at the requested spacing.\\
  \addlinespace[2pt]
  Rectangle formation & Tabletop $XY$ intersection of the red cross. & Arrange four upright bottles at the corners of the requested rectangle from the cross along $+X$ and $+Y$.\\
  \addlinespace[2pt]
  Circular placement & Tabletop $XY$ center of the red mark. & Place three upright dolls around the red mark at the given radius and three bearings counterclockwise from $+X$.\\
\end{catalogrows} \\
\midrule
\catalogcategory{Composite Geometric\\Manipulation (CGM)} &
\begin{catalogrows}
  Arc slide & Tabletop $XY$ center and radius of the carriage's circular path. & Slide the carriage toward the blue stop by the requested arc length, measured at its center mark.\\
  \addlinespace[2pt]
  Stack to height & Height of each of six blocks. & Build one stable tower of the given height from a subset of blocks. Its base rests on the table and all tower blocks lie in the green region.\\
\end{catalogrows} \\
\bottomrule
\end{tabular}
\end{table*}

\section{Experimental Setup for Failure Analysis and Intervention}
\label{app:measurement-intervention}

This appendix details the diagnosis and intervention in Sec.~\paperref{sec:failure-analysis}{4.3}. We first examine whether Astra's QA estimates suffice to select the requested screwdriver and how its independent execution differs. We then test whether explicitly requiring measurement and comparison improves execution, followed by an additional validation on volume selection.
\par

\subsection{Paired QA--Execution Diagnosis}
\label{app:paired-qa-execution-diagnosis}

\noindent\textbf{Matched layouts and selection diagnostic.}
We use GPT-6 Astra's ten standard length-selection layouts, seeds 100--109. Embodied Metric QA and Metric-Constrained Execution run independently from the same saved initial layout. The standard QA score evaluates numerical errors across all five candidates. To determine whether these estimates suffice for target selection, we additionally select the candidate whose reported length is uniquely closest to the requested length and compare its identity with the target in the saved layout. Candidate identities follow the QA ordering of lanes by increasing initial $Y$ coordinate. Missing estimates and ties count as unsuccessful identification. This offline diagnostic selects the correct candidate in 10/10 layouts, whereas independent execution succeeds in 2/10. The QA estimates are not supplied to the execution runs.

Table~\ref{tab:qa-selection-execution} compares the target selected from Astra's QA estimates with the observed outcomes of independent execution runs on the same layouts.

\begin{table}[t]
    \caption{\textbf{QA-derived selection and execution.} Each task uses ten matched layouts. Wrong placements count episodes ending with an incorrect object fully inside the destination.}
    \centering
    \setlength{\tabcolsep}{4pt}
    \newcommand{\qaheading}[1]{\begin{tabular}[c]{@{}>{\bfseries}c@{}}#1\end{tabular}}
    \begin{tabular*}{\linewidth}{@{\extracolsep{\fill}}lccc@{}}
        \toprule
        \qaheading{Task} & \qaheading{Correct\\QA choice} & \qaheading{Execution\\success} & \qaheading{Wrong-object\\placement} \\
        \midrule
        Length & 10/10 & 2/10 & 3/10 \\
        Volume & 10/10 & 3/10 & 4/10 \\
        \bottomrule
    \end{tabular*}
    \label{tab:qa-selection-execution}
\end{table}

\noindent\textbf{Trajectory audit.}
We inspect the execution trajectories to distinguish scale calibration from candidate identification. A trajectory counts as performing calibration when it includes an accepted translation before the first gripper closure and explicitly relates that displacement to physical scale in its action notes. Nine of the ten trajectories meet this criterion. Of these nine, five explicitly name an incorrect candidate, identified by matching the stated lane or ordering to the saved layout. This audit records the model's stated choice, separately from the object physically grasped or finally placed. Reported choices and completion judgments are checked against layout quantities and native terminal evaluations. These observations motivate testing whether an explicit requirement to measure and compare all candidates improves execution.

\subsection{Measurement-Guided Execution Experiment}
\label{app:measurement-guided-execution}

\noindent\textbf{Instruction and paired setup.}
We evaluate GPT-6 Astra with medium reasoning on Franka Panda using 40 additional length-selection layouts, seeds 110--149. Each layout is run once with the original task instruction and once with the following instruction appended:
\begin{quote}
\begin{minipage}{\linewidth}
\small
Before selecting or grasping a screwdriver, actively interact with the scene by moving the robot/cameras to measure the total tip-to-handle-end length of each of the five screwdrivers in centimetres. Compare the measured lengths with the requested length to identify the target, then complete the pick-and-place task.
\end{minipage}
\end{quote}
Both conditions use the same frozen source version, system prompt, tool definitions, layout, and initial robot state, with limits of 800 control steps and 100 model calls per episode. Runs are paired by seed. The 80 episodes run across five nodes, with both conditions for each seed assigned to the same GPU in separate simulation processes. All episodes have valid records, without retries. These additional layouts do not have paired QA runs.

\noindent\textbf{Outcome and behavior definitions.}
A wrong-object placement is counted when exactly one candidate ends fully inside the destination and the evaluator reports a positive length error. This count excludes incorrect choices that never reach full containment. To assess measurement coverage, we inspect whether the trajectory explicitly reports a length estimate for each of the five identifiable candidates before grasping. This records the presence of candidate-wise estimates, not their numerical accuracy.

\noindent\textbf{Remaining failures.}
Observed failures include an inaccurate length estimate leading to an incorrect choice and incomplete containment after correct selection; the latter occurs in seed 137. Thus, the guided procedure still depends on measurement accuracy and physical manipulation.

The comparison evaluates the complete appended instruction, which jointly specifies active measurement, candidate coverage, length endpoints, units, and comparison before grasping. It does not isolate the contribution of any one component or establish which behavior mediates the improvement.

\subsection{Additional Validation on Volume Selection}
\label{app:volume-selection-validation}

We repeat the paired intervention on GPT-6 Astra's volume-selection task using 40 further layouts, seeds 150--189. The model, reasoning setting, frozen source revision, system prompt, tool definitions, and Franka Panda configuration match the length intervention. Each episode permits 2,000 control steps and 100 model calls. The original condition uses the unmodified task instruction; the guided condition appends:
\begin{quote}
\begin{minipage}{\linewidth}
\small
Before selecting or grasping a cuboid, actively interact with the scene by moving the robot/cameras to measure the length, width, and height of each of the five cuboids in centimetres. Estimate each cuboid's volume from these measurements and compare the estimated volumes with the requested volume to identify the target, then complete the pick-and-place task.
\end{minipage}
\end{quote}
Both conditions use the same 40 layouts and are paired by seed, yielding 80 valid episodes. Success is determined by the task evaluator. Wrong-object placement uses the same full-containment criterion as above, with a positive volume error identifying a wrong-volume candidate.

Guidance increases success from 2/40 (5.0\%) to 15/40 (37.5\%), while wrong-object placements decrease from 6/40 to 5/40. This additional task supports the benefit of measurement-and-comparison guidance beyond length selection. However, the small change in wrong-object placements does not establish that the success gain arises through the same failure reduction pattern as in length selection.
Table~\ref{tab:measurement-guidance} compares the effect of guidance across the two selection tasks.

\begin{table}[t]
    \caption{\textbf{Effect of measurement and comparison guidance.} Each task uses 40 matched layouts. Success gains are in percentage points (pp). Changes in wrong placements are episode counts.}
    \centering
    \begin{adjustbox}{max width=\linewidth}
    \begin{tabular*}{\linewidth}{@{\extracolsep{\fill}}lrrr@{}}
        \toprule
        \textbf{Task} & \textbf{Original} & \textbf{Guided} & \textbf{Change} \\
        \midrule
        \multicolumn{4}{@{}l}{\underline{\textit{Execution success}}} \\
        Length & 9/40 (22.5\%) & 25/40 (62.5\%) & +40.0 pp \\
        Volume & 2/40 (5.0\%) & 15/40 (37.5\%) & +32.5 pp \\
        \addlinespace
        \multicolumn{4}{@{}l}{\underline{\textit{Wrong-object placement}}} \\
        Length & 8/40 & 1/40 & $-7$ \\
        Volume & 6/40 & 5/40 & $-1$ \\
        \bottomrule
    \end{tabular*}
    \end{adjustbox}
    \label{tab:measurement-guidance}
\end{table}
\section{Framework Implementation}
\label{app:model-simulation}

\begin{figure*}[t]
\centering
\setlength{\tabcolsep}{0pt}
\begin{tabular*}{\textwidth}{@{\extracolsep{\fill}}cccccc@{}}
\includegraphics[width=0.15\textwidth]{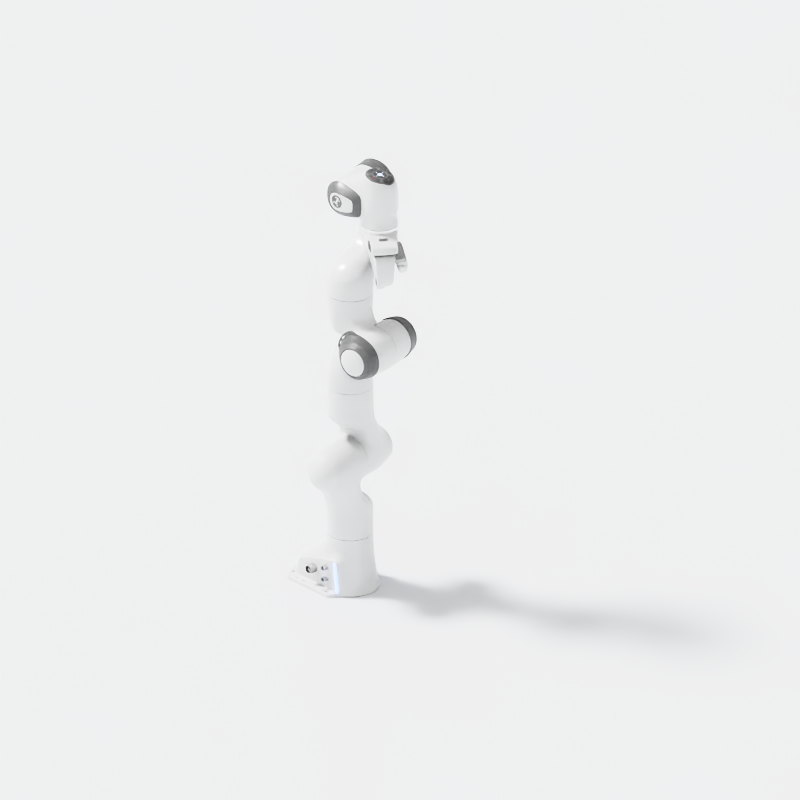} &
\includegraphics[width=0.15\textwidth]{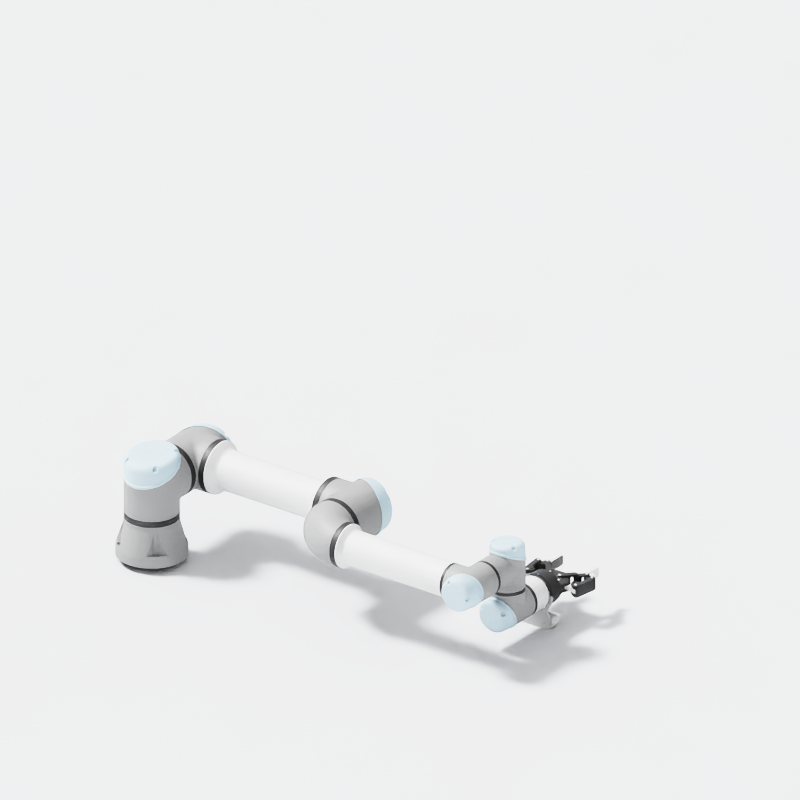} &
\includegraphics[width=0.15\textwidth]{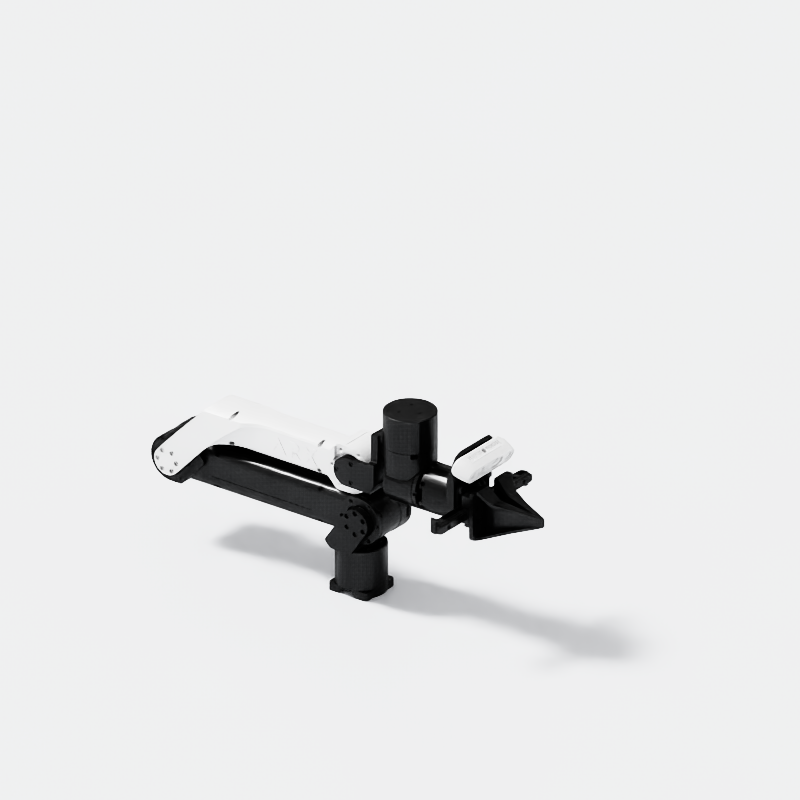} &
\includegraphics[width=0.15\textwidth]{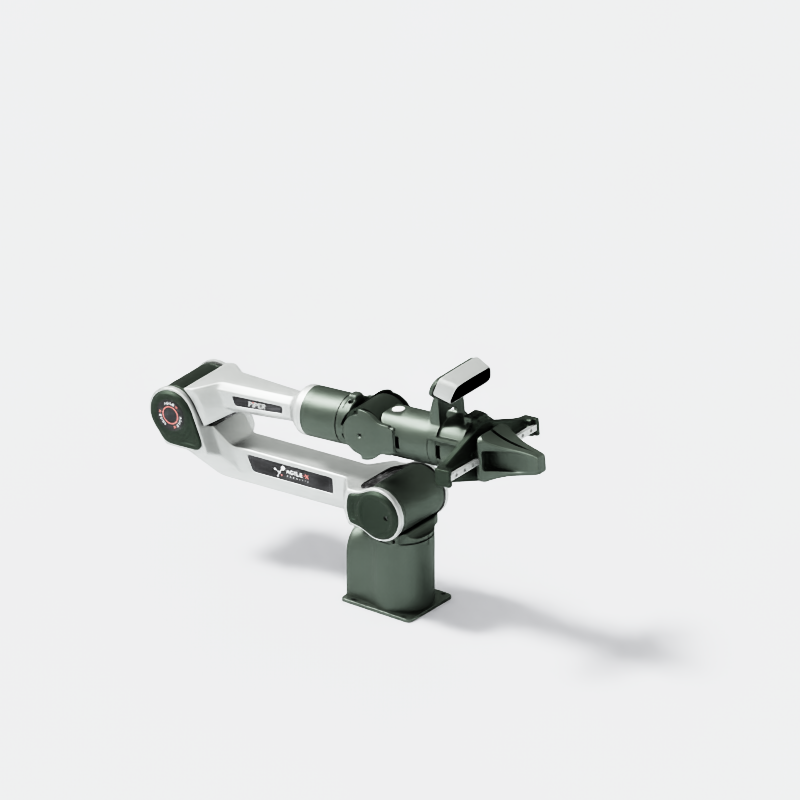} &
\includegraphics[width=0.15\textwidth]{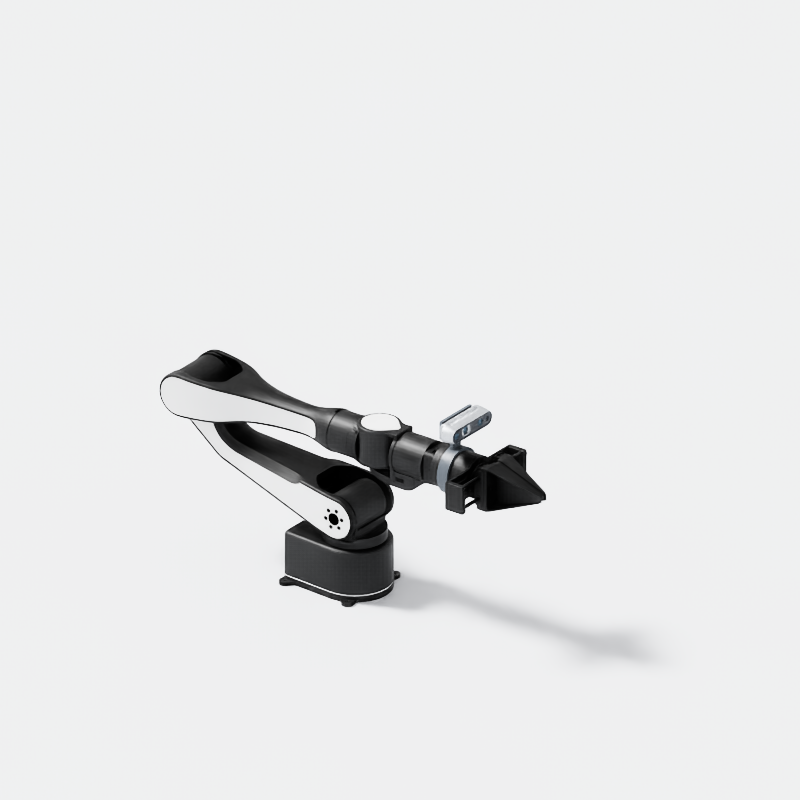} &
\includegraphics[width=0.15\textwidth]{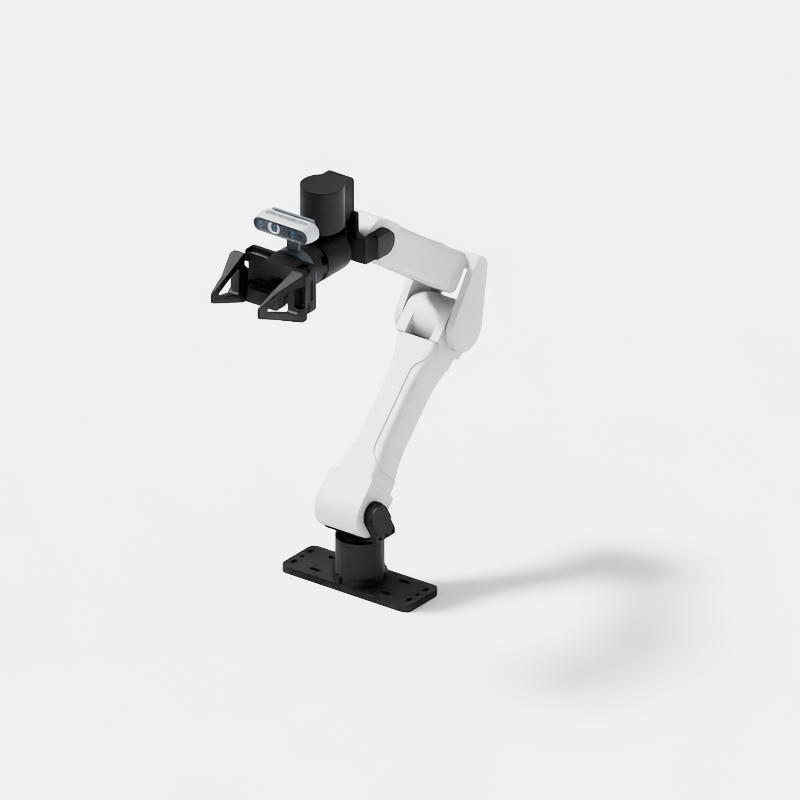} \\[2pt]
\scriptsize\textbf{(a) Franka Panda} &
\scriptsize\textbf{(b) UR5e} &
\scriptsize\textbf{(c) ARX-X5} &
\scriptsize\textbf{(d) PiPER} &
\scriptsize\textbf{(e) Airbot Play} &
\scriptsize\textbf{(f) YAM}
\end{tabular*}
\caption{\textbf{Supported robot platforms.} All six robots share an interface for setting end-effector poses and gripper openings.}
\label{fig:robot-platforms}
\end{figure*}

\subsection{Model Inference Configurations}
\label{app:inference}

We evaluate nine VLMs under both Embodied Metric QA and
Metric-Constrained Execution. Each model is evaluated on 20 tasks with 10 seeds per
task under each protocol, yielding 3,600 trajectories in total.
Reasoning effort is set to high for DeepSeek V4.1 Flash and Kimi K3.1 Pro,
and medium for GPT-6 Astra, GPT-6.1 Sol, GPT-6.1 Terra, GPT-6 Luna,
Claude Opus 5.5, Qwen 3.8 Max, and Gemini 4 Hydrogen.
Each episode allows at most 100 model requests.
Since a single motion call can execute multiple control steps, each episode
is also subject to a task-specific limit on simulation control steps.

\subsection{Robot Platforms}
\label{app:robot-platforms}

The framework supports six robot platforms: Franka Panda, UR5e, ARX-X5,
PiPER, Airbot Play, and YAM (Fig.~\ref{fig:robot-platforms}). Each platform
is described by its simulation asset, kinematic model, arm joints, tool center point (TCP)
transform, gripper mapping, and wrist-camera attachment. These configurations
provide a unified tool-call interface for specifying Cartesian end-effector
targets and gripper openings across the six platforms. The joint counts below exclude gripper
joints, and aperture ranges refer to the configured simulation grippers.

\begin{table*}[t]
\centering
\footnotesize
\setlength{\tabcolsep}{3pt}
\renewcommand{\arraystretch}{1.08}
\caption{\textbf{Tool interfaces.} For each tool, the table lists its inputs, the actions it triggers, and whether the episode continues or ends.}
\label{tab:tool-interfaces}
\begin{adjustbox}{max width=\linewidth}
\begin{tabular*}{\linewidth}{@{\extracolsep{\fill}}
l
>{\raggedright\arraybackslash}m{0.17\textwidth}
>{\raggedright\arraybackslash}m{0.23\textwidth}
>{\raggedright\arraybackslash}m{0.27\textwidth}
>{\raggedright\arraybackslash}m{0.17\textwidth}@{}}
\toprule
\textbf{Tool name} & \textbf{Purpose} & \textbf{Tool input} &
\textbf{Actions performed} & \textbf{Post-call status} \\
\midrule
\textbf{move\_eef} &
Move the end effectors and control the grippers. &
Target positions, orientations, and gripper openings for both arms, plus an action explanation. &
Validate targets, plan and execute arm motion, then execute gripper actions. &
Continues. \\
\midrule
\textbf{done} &
Declare task completion. &
None. &
Hold the current control command and complete task-success verification. &
Ends. \\
\midrule
\textbf{answer} &
Submit final numerical answers. &
All required answers, each with a name and numerical value. &
Validate answers, convert units, and record them for scoring. &
Ends after successful submission; continues if validation fails. \\
\bottomrule
\end{tabular*}
\end{adjustbox}
\end{table*}

\smallskip\noindent\textbf{Franka Panda.}
Panda has seven arm joints and a two-finger gripper with a configured aperture
of 0--80 mm. Its TCP is attached to the hand through a fixed transform, and
the two finger joints are mapped to a single opening command.\par\noindent
\textbf{UR5e.}
UR5e has six arm joints: three shoulder/elbow joints and three wrist joints.
Its simulated two-finger gripper uses a coupled linkage with an aperture of
0--87.1 mm. The framework converts the requested opening into the linkage's
driving-joint angle and defines the TCP at the gripper frame.\par\noindent
\textbf{ARX-X5.}
ARX-X5 has six arm joints and two translating fingers with a configured
aperture of 0--88 mm. Its TCP is defined by a fixed offset from the final
arm link, aligning Cartesian commands with the grasp region between the fingers.\par\noindent
\textbf{PiPER.}
PiPER has six arm joints and a two-finger gripper with a configured aperture
of 0--100 mm. A fixed offset from the asset's gripper-center frame locates
the TCP at the physical center of the fingers. The camera is
attached to the wrist link.\par\noindent
\textbf{Airbot Play.}
Airbot Play has six arm joints and a two-finger gripper with a configured
aperture of 0--80 mm. Its TCP transform shifts the asset's fingertip reference
to the center of the finger contact surfaces; the wrist-camera transform is
specified separately.\par\noindent
\textbf{YAM.}
YAM has six arm joints and a two-finger gripper with a configured aperture
of 0--93.9 mm. Its finger joints open in the negative joint direction, which
the gripper mapping converts to the same normalized opening convention used
by the other platforms.

\subsection{Simulation Setup}
\label{app:simulation}

The model receives RGB images from three viewpoints: one fixed external
camera and two wrist-mounted cameras, all with a resolution of
$640\times480$. The wrist cameras move with the arms, allowing the model
to actively adjust its viewpoints. The model also receives robot-state
feedback, including measured TCP poses, gripper openings, and joint angles.

The simulation is built on Isaac Lab, with a physics frequency of 120 Hz
and a control frequency of 30 Hz. cuRobo plans joint-space trajectories
from the TCP targets specified by the model. These trajectories are
executed through joint-position commands, with gripper actions performed
after arm motion.

\subsection{Tool Interfaces}
\label{app:tools}

Table~\ref{tab:tool-interfaces} describes the \textit{move\_eef},
\textit{done}, and \textit{answer} interfaces. Both Metric-Constrained
Execution and Embodied Metric QA use \textit{move\_eef} to control the
robot. Metric-Constrained Execution uses \textit{done} to declare task
completion, whereas Embodied Metric QA uses \textit{answer} to submit
final answers.

\textit{move\_eef} moves each TCP to an absolute target position in the
environment coordinate frame.
Positions are specified in metres. Orientations use three angles in degrees:
pitch\_deg, roll\_deg, and yaw\_deg. Starting from a vertically downward
grasp, these rotations are applied in that order about the fixed
environment-frame $x$, $y$, and $z$ axes. The gripper command ranges from
0 (fully closed) to 1 (fully open), with intermediate values mapped to
the robot's gripper-joint positions.

For Embodied Metric QA, answer units are specified by the task:
centimetres for lengths, degrees for angles, square centimetres for areas,
and cubic centimetres for volumes.

\section{Scoring Details}
\label{app:scoring-details}

\begin{table}[t]
\centering
\small
\caption{\textbf{QA scoring cutoffs.} A quantity earns zero credit if its error reaches or exceeds its cutoff.}
\label{tab:qa-cutoffs}
\begin{tabular}{lc}
\toprule
\textbf{Quantity} & \textbf{Cutoff $T_i$} \\
\midrule
Length, position, or distance & $1\,\mathrm{cm}$ \\
Angle or direction & $1^\circ$ \\
Area & $2\,\mathrm{cm}^{2}$ \\
Volume & $5\,\mathrm{cm}^{3}$ \\
\bottomrule
\end{tabular}
\end{table}

Scores range from 0 to 100; higher is better. Task definitions are in Appendix~\ref{app:tasks}.

\subsection{Per-Episode Scoring}
\label{app:task-scoring-rules}

\paragraph{Error measures.}
\label{app:error-measures}

Let $m\in\{\mathrm{QA},\mathrm{exec}\}$ denote the evaluation type. For index $i$, define the error as
\begin{equation}
e_i^{(m)}=\mathcal D_{\tau_i}(\hat q_i,q_i),
\qquad \tau_i\in\{\ell,\theta,A,\mathcal V\},
\label{eq:appendix-quantity-error}
\end{equation}
Here, $i$ indexes queried quantities for QA or scored components for Execution; $j$ denotes the component index in the execution scoring formula below. $\hat q_i$ is the predicted value for QA or achieved value for Execution, and $q_i$ is the corresponding ground-truth or target. The type index $\tau_i$ identifies length, angle, area, or volume. Length, area, and volume use absolute error; position uses Euclidean distance in length units; angle and direction use angular error. For headings with $\hat\theta,\theta\in[0^\circ,360^\circ)$,
\begin{equation}
e_{\theta}^{(m)}=\min\left(|\hat\theta-\theta|,\,360^\circ-|\hat\theta-\theta|\right).
\label{eq:appendix-heading-error}
\end{equation}

\begin{table*}[t]
\centering
\footnotesize
\setlength{\tabcolsep}{3pt}
\caption{\textbf{Task-specific validity conditions for Metric-Constrained Execution.} All listed conditions must hold for a valid episode.}
\label{tab:execution-validity}
\setlength{\aboverulesep}{.55ex}
\setlength{\belowrulesep}{.55ex}
\newcommand{\validitycategory}[1]{\parbox[c]{.10\textwidth}{\raggedright #1}}
\newenvironment{validityrows}{%
  \begin{tabular}[c]{@{} >{\raggedright\arraybackslash}m{.22\textwidth}
                         >{\raggedright\arraybackslash}m{\dimexpr.68\textwidth-4\tabcolsep\relax} @{}}%
}{\end{tabular}}
\begin{tabular}{@{}cc@{}}
\toprule
\validitycategory{\textbf{Category}} &
\begin{validityrows}
  \textbf{Task} & \textbf{Required validity conditions} \\
\end{validityrows} \\
\midrule
\validitycategory{GAS} &
\begin{validityrows}
  Length selection & The target screwdriver is inside the toolbox, and every other screwdriver is outside. \\
  Height selection & The target cup is upright, and its top-view outline is fully inside the red platform. \\
  Area selection & The target plate or tray is inside the red region and faces upward; every other candidate is outside. \\
  Volume selection & The target cuboid is inside the white region, and every other cuboid is outside. \\
\end{validityrows} \\
\midrule
\validitycategory{DDC} &
\begin{validityrows}
  Linear sliding & No additional condition. \\
  Drawer pulling & No additional condition. \\
  Object pushing & No additional condition. \\
  Metric overhang push & The board is flat and supported above the platform. \\
  Surface-gap placement & Both Rubik's cubes are upright. \\
  Metric-gap placement & Both shampoo bottles are upright. \\
\end{validityrows} \\
\midrule
\validitycategory{ARC} &
\begin{validityrows}
  Pointer rotation & No additional condition. \\
  Rod-angle placement & The yellow rod is entirely inside the target circle. \\
  Laptop opening & No additional condition. \\
\end{validityrows} \\
\midrule
\validitycategory{SPF} &
\begin{validityrows}
  Polar placement & The cola bottle is upright. \\
  Two-anchor placement & The perfume bottle is upright and lies on the required side of the directed red-to-blue line. \\
  Equal-spacing placement & All four bowls are upright. \\
  Rectangle formation & All four bottles are upright. \\
  Circular placement & All three dolls are upright. \\
\end{validityrows} \\
\midrule
\validitycategory{CGM} &
\begin{validityrows}
  Arc slide & No additional condition. \\
  Stack to height & The blocks form one contact-supported tower with a unique tabletop root; every stack member and every block overlapping the green region lies entirely inside it. \\
\end{validityrows} \\
\bottomrule
\end{tabular}
\end{table*}

\begin{table*}[t]
\centering
\footnotesize
\setlength{\tabcolsep}{3pt}
\renewcommand{\arraystretch}{.95}
\caption{\textbf{Embodied Metric QA per-task results.} Scores are averaged over ten seeds. In each row, \textbf{bold} marks the highest score and \underline{underlining} marks the second-highest, including ties.}
\label{tab:qa-per-task}
\begin{adjustbox}{max width=\linewidth}
\begin{tabular*}{\linewidth}{@{\extracolsep{\fill}}ll*{9}{r}@{}}
\toprule
\textbf{Category} & \textbf{Task} & \textbf{Astra} & \textbf{Sol} & \textbf{Terra} & \textbf{Luna} & \textbf{Opus} & \textbf{DeepSeek} & \textbf{Qwen} & \textbf{Kimi} & \textbf{Hydrogen} \\
\midrule
\multirow{4}{*}{GAS} & Length selection & \textbf{91.56} & 38.71 & \underline{72.44} & 29.91 & 55.95 & 23.45 & 62.26 & 33.40 & 18.04 \\
 & Height selection & \underline{57.55} & \textbf{69.99} & 36.52 & 10.38 & 25.90 & 8.72 & 13.76 & 21.62 & 21.02 \\
 & Area selection & \textbf{59.98} & \underline{23.80} & 21.83 & 11.47 & 5.60 & 6.95 & 4.30 & 21.11 & 4.74 \\
 & Volume selection & \textbf{73.07} & \underline{21.20} & 0.20 & 2.00 & 5.60 & 2.00 & 4.71 & 5.20 & 0.00 \\
\midrule
\multirow{6}{*}{DDC} & Linear sliding & \textbf{46.11} & \underline{45.71} & 31.48 & 8.93 & 33.08 & 7.37 & 21.07 & 40.79 & 10.79 \\
 & Drawer pulling & 46.69 & \textbf{90.02} & \underline{46.81} & 25.18 & 39.34 & 10.97 & 19.07 & 25.00 & 24.04 \\
 & Object pushing & \textbf{98.10} & \underline{87.33} & 48.58 & 24.38 & 82.72 & 46.19 & 27.08 & 51.76 & 6.86 \\
 & Metric overhang push & \textbf{95.53} & 43.88 & 43.84 & 4.71 & 66.77 & 41.09 & \underline{76.60} & 68.22 & 47.93 \\
 & Surface-gap placement & \underline{98.33} & \textbf{98.45} & 47.42 & 42.77 & 95.49 & 74.70 & 73.57 & 74.22 & 78.63 \\
 & Metric-gap placement & \textbf{98.47} & 81.43 & 75.28 & 42.45 & \underline{85.17} & 60.46 & 36.20 & 46.03 & 77.98 \\
\midrule
\multirow{3}{*}{ARC} & Pointer rotation & \underline{94.77} & \textbf{96.83} & 66.85 & 13.56 & 89.14 & 21.40 & 51.28 & 49.35 & 31.11 \\
 & Rod-angle placement & 41.40 & \underline{75.59} & 52.50 & 10.00 & 69.90 & 23.00 & 69.78 & \textbf{76.00} & 61.15 \\
 & Laptop opening & \textbf{90.93} & \underline{85.48} & 20.08 & 17.23 & 18.81 & 15.51 & 29.74 & 19.99 & 16.66 \\
\midrule
\multirow{5}{*}{SPF} & Polar placement & \textbf{99.27} & \underline{99.05} & 55.70 & 9.41 & 95.64 & 32.18 & 73.24 & 55.75 & 80.79 \\
 & Two-anchor placement & \textbf{98.97} & \underline{98.10} & 8.79 & 27.73 & 89.07 & 40.61 & 76.06 & 63.07 & 67.50 \\
 & Equal-spacing placement & \textbf{98.89} & \underline{98.30} & 37.63 & 19.25 & 89.78 & 50.18 & 37.10 & 32.24 & 64.27 \\
 & Rectangle formation & \textbf{98.95} & \underline{98.93} & 84.19 & 9.77 & 83.55 & 29.20 & 63.97 & 56.49 & 67.63 \\
 & Circular placement & \textbf{98.87} & 61.26 & 79.59 & 27.55 & \underline{97.99} & 46.24 & 67.67 & 52.04 & 70.24 \\
\midrule
\multirow{2}{*}{CGM} & Arc slide & \textbf{91.41} & \underline{71.75} & 30.41 & 21.94 & 8.21 & 15.00 & 23.21 & 19.89 & 10.00 \\
 & Stack to height & \underline{90.29} & \textbf{91.17} & 20.37 & 18.00 & 28.58 & 15.70 & 17.95 & 40.30 & 15.00 \\
\bottomrule
\end{tabular*}
\end{adjustbox}
\end{table*}

\begin{table*}[t]
\centering
\footnotesize
\setlength{\tabcolsep}{3pt}
\renewcommand{\arraystretch}{.95}
\caption{\textbf{Metric-Constrained Execution per-task results.} Scores are averaged over ten seeds. In each row, \textbf{bold} marks the highest score and \underline{underlining} marks the second-highest, including ties.}
\label{tab:exec-per-task}
\begin{adjustbox}{max width=\linewidth}
\begin{tabular*}{\linewidth}{@{\extracolsep{\fill}}ll*{9}{r}@{}}
\toprule
\textbf{Category} & \textbf{Task} & \textbf{Astra} & \textbf{Sol} & \textbf{Terra} & \textbf{Luna} & \textbf{Opus} & \textbf{DeepSeek} & \textbf{Qwen} & \textbf{Kimi} & \textbf{Hydrogen} \\
\midrule
\multirow{4}{*}{GAS} & Length selection & \underline{20.00} & \underline{20.00} & \underline{20.00} & 0.00 & \textbf{40.00} & 10.00 & \underline{20.00} & 0.00 & \underline{20.00} \\
 & Height selection & \textbf{20.00} & \underline{10.00} & \textbf{20.00} & 0.00 & 0.00 & 0.00 & \underline{10.00} & 0.00 & 0.00 \\
 & Area selection & \textbf{50.00} & 20.00 & \underline{40.00} & 20.00 & 30.00 & 0.00 & 0.00 & 0.00 & 10.00 \\
 & Volume selection & \underline{30.00} & \textbf{60.00} & 10.00 & 10.00 & \underline{30.00} & 10.00 & 10.00 & 20.00 & 0.00 \\
\midrule
\multirow{6}{*}{DDC} & Linear sliding & \textbf{76.96} & 49.56 & \underline{49.63} & 28.55 & 29.54 & 7.11 & 17.17 & 43.93 & 48.19 \\
 & Drawer pulling & \textbf{49.27} & \underline{46.22} & 18.15 & 0.00 & 42.80 & 5.33 & 8.61 & 6.98 & 19.54 \\
 & Object pushing & \textbf{71.51} & \underline{29.03} & 12.50 & 3.80 & 8.71 & 6.66 & 0.00 & 10.57 & 1.61 \\
 & Metric overhang push & \textbf{89.58} & \underline{50.92} & 27.04 & 30.55 & 17.74 & 7.81 & 10.49 & 3.06 & 11.42 \\
 & Surface-gap placement & \textbf{61.14} & \underline{60.06} & 30.57 & 10.43 & 10.83 & 0.00 & 0.00 & 21.35 & 0.39 \\
 & Metric-gap placement & \textbf{62.26} & 11.60 & 4.36 & 0.00 & \underline{21.25} & 0.00 & 0.00 & 0.00 & 0.00 \\
\midrule
\multirow{3}{*}{ARC} & Pointer rotation & \textbf{58.76} & 34.59 & \underline{35.17} & 0.00 & 4.97 & 0.00 & 0.00 & 22.58 & 0.00 \\
 & Rod-angle placement & \textbf{71.00} & 24.28 & 11.79 & 3.87 & 12.75 & 3.44 & 7.93 & 9.11 & \underline{32.56} \\
 & Laptop opening & \textbf{55.55} & 6.36 & 0.00 & 0.00 & 11.71 & 3.97 & 0.00 & 0.00 & \underline{22.55} \\
\midrule
\multirow{5}{*}{SPF} & Polar placement & \textbf{69.51} & \underline{8.08} & 5.68 & 0.00 & 0.00 & 0.00 & 0.00 & 0.00 & 4.82 \\
 & Two-anchor placement & \underline{36.54} & \textbf{52.50} & 13.70 & 8.27 & 4.01 & 0.00 & 12.61 & 12.17 & 13.80 \\
 & Equal-spacing placement & \textbf{89.80} & \underline{68.75} & 6.49 & 0.00 & 2.36 & 0.00 & 0.00 & 1.40 & 0.00 \\
 & Rectangle formation & \textbf{18.94} & \underline{0.00} & \underline{0.00} & \underline{0.00} & \underline{0.00} & \underline{0.00} & \underline{0.00} & \underline{0.00} & \underline{0.00} \\
 & Circular placement & \textbf{78.97} & \underline{26.97} & 10.52 & 3.57 & 0.00 & 0.00 & 0.00 & 0.00 & 0.00 \\
\midrule
\multirow{2}{*}{CGM} & Arc slide & \textbf{54.11} & \underline{49.10} & 25.44 & 7.64 & 28.34 & 0.00 & 0.00 & 6.65 & 1.72 \\
 & Stack to height & \textbf{39.86} & \underline{29.47} & 10.42 & 0.00 & 0.06 & 9.61 & 0.00 & 0.00 & 0.00 \\
\bottomrule
\end{tabular*}
\end{adjustbox}
\end{table*}

\subsubsection{Embodied Metric QA}
\label{app:qa-scoring}

The per-episode QA score is computed as in Eq.~\paperref{eq:qa_score}{6}:
\begin{equation}
S_{\mathrm{QA}}=\frac{100}{N}\sum_{i=1}^{N}\max\left(0,1-\frac{e_i^{\mathrm{QA}}}{T_i}\right).
\label{eq:appendix-qa-score}
\end{equation}
$N$ is the number of queried quantities. Here, $e_i^{\mathrm{QA}}$ is the error defined above for the $i$-th queried quantity, and $T_i$ is its cutoff in Table~\ref{tab:qa-cutoffs}. Queries are equally weighted; a position or direction vector counts as one. Missing or invalid answers receive zero credit and remain in $N$.

\begingroup
\setlength{\abovedisplayskip}{6pt plus .5pt minus 1pt}
\setlength{\belowdisplayskip}{6pt plus .5pt minus 1pt}
\setlength{\abovedisplayshortskip}{4pt plus .5pt}
\setlength{\belowdisplayshortskip}{4pt plus .5pt}
\subsubsection{Metric-Constrained Execution}
\label{app:execution-scoring}

The binary validity indicator $V$ equals 1 if all task-specific conditions in Table~\ref{tab:execution-validity} are satisfied, and 0 otherwise. For continuous tasks, following Eq.~\paperref{eq:score}{7},
\begin{equation}
S_{\mathrm{exec}}=100V\min_{1\leq j\leq J}\max\left(0,1-\frac{e_j^{\mathrm{exec}}}{T_j}\right).
\label{eq:appendix-continuous-execution-score}
\end{equation}
Here, $J$ is the number of scored components, $j$ indexes them, $e_j^{\mathrm{exec}}$ is the corresponding error, and $T_j$ is its zero-score cutoff (1 cm for length/position and $1^\circ$ for angle). Discrete selection follows Sec.~\paperref{sec:protocols}{3.3}:
\begin{equation}
S_{\mathrm{exec}}=100V\,\mathbf{1}[\mathcal C_{\mathrm{sel}}].
\label{eq:appendix-discrete-execution-score}
\end{equation}
$\mathcal C_{\mathrm{sel}}$ denotes successful completion of the selection objective, requiring a valid, correct selection as defined in Sec.~\paperref{sec:protocols}{3.3}. Continuous-score cutoffs are distinct from task-success tolerances.
\par

\subsection{Score Aggregation}
\label{app:score-aggregation}

Let $S_{t,r}^{(m)}$ denote the score for task $t$ and episode $r$, using the evaluation type $m$ defined above. We omit the model index for clarity. The same aggregation is applied separately to QA and Execution. Here, $N$ denotes the number of evaluated episodes per task ($N=10$ in our experiments). The scorer requires $N$ completed episode records per task; a missing or incomplete record prevents a complete task mean, while recorded unsuccessful episodes and zero scores remain in the denominator. Let $\mathcal T_c$ be the tasks in category $c$, and let $\mathcal C$ be the five categories. The task, category, and overall means are
\begin{align}
\bar S_t^{(m)}&=\frac{1}{N}\sum_{r=1}^{N}S_{t,r}^{(m)},\label{eq:appendix-task-mean}\\
\bar S_c^{(m)}&=\frac{1}{|\mathcal T_c|}\sum_{t\in\mathcal T_c}\bar S_t^{(m)},\label{eq:appendix-category-mean}\\
\bar S^{(m)}&=\frac{1}{|\mathcal C|}\sum_{c\in\mathcal C}\bar S_c^{(m)}.\label{eq:appendix-overall-mean}
\end{align}
Each average weights its terms equally. Tables~\ref{tab:qa-per-task} and~\ref{tab:exec-per-task} report per-task scores for all nine models. Means and rankings use unrounded values.
\par
\endgroup

\section{Cross-Platform Execution Evaluation}
\label{app:additional-model-evaluation}

\begin{table}[!htbp]
\caption{\textbf{GPT-6 Astra execution across robot platforms.} Each platform is evaluated on 20 tasks with ten seeds per task (200 episodes). Scores range from 0 to 100 (higher is better). Mean equally weights the five category scores.}
\label{tab:appendix-robot-execution}
\centering
\footnotesize
\setlength{\tabcolsep}{2pt}
\begin{tabular*}{\columnwidth}{@{\extracolsep{\fill}}lrrrrrr@{}}
\toprule
\textbf{Robot} & \textbf{GAS} & \textbf{DDC} & \textbf{ARC} & \textbf{SPF} & \textbf{CGM} & \textbf{Mean} \\
\midrule
Franka Panda & 30.00 & 68.45 & 61.77 & 58.75 & 46.98 & 53.19 \\
PiPER & 32.50 & 24.08 & 25.26 & 13.04 & 18.23 & 22.62 \\
UR5e & 45.00 & 50.88 & 53.82 & 55.87 & 63.72 & 53.86 \\
\bottomrule
\end{tabular*}
\par\vspace{3pt}\noindent
\parbox{\columnwidth}{\raggedright
All rows use GPT-6 Astra with medium reasoning. Task-category abbreviations follow Table~\paperref{tab:robometrix-qa-20}{2}. The Franka Panda row reproduces the main-text baseline. Mean is computed from unrounded category scores.}
\end{table}

The framework supports six simulated robot platforms through a common control interface (Appendix~\ref{app:robot-platforms}). For the supplementary evaluation, we selected PiPER and UR5e for their widespread use in robotic manipulation research and frequent use in policy evaluations. Both have six-degree-of-freedom arms and differ from the seven-degree-of-freedom Franka Panda in their arm kinematics and gripper configurations. Table~\ref{tab:appendix-robot-execution} compares all three platforms on the same 20 tasks using seeds 100--109 for each task.

Franka Panda and UR5e have similar category-balanced means (53.19 and 53.86), but Franka Panda scores higher in DDC, ARC, and SPF, whereas UR5e scores higher in GAS and CGM. PiPER scores lower overall (22.62), although its GAS score exceeds Franka Panda's (32.50 versus 30.00). This comparison reveals variation across robot configurations.

\clearpage
\end{document}

%% file: main.bib
@String(CVPR= {IEEE Conf. Comput. Vis. Pattern Recog.})

@String(CVPR  = {CVPR})

@article{mittal2025isaaclab,
  title   = {{Isaac Lab}: A {GPU}-Accelerated Simulation Framework for Multi-Modal Robot Learning},
  author  = {Mayank Mittal and Pascal Roth and James Tigue and Antoine Richard and Octi Zhang and Peter Du and
    Antonio Serrano-Mu{\~n}oz and Xinjie Yao and Ren{\'e} Zurbr{\"u}gg and Nikita Rudin and
    Lukasz Wawrzyniak and Milad Rakhsha and Alain Denzler and Eric Heiden and Ales Borovicka and
    Ossama Ahmed and Iretiayo Akinola and Abrar Anwar and Mark T. Carlson and Ji Yuan Feng and
    Animesh Garg and Renato Gasoto and Lionel Gulich and Yijie Guo and M. Gussert and Alex Hansen and
    Mihir Kulkarni and Chenran Li and Wei Liu and Viktor Makoviychuk and Grzegorz Malczyk and
    Hammad Mazhar and Masoud Moghani and Adithyavairavan Murali and Michael Noseworthy and
    Alexander Poddubny and Nathan Ratliff and Welf Rehberg and Clemens Schwarke and Ritvik Singh and
    James Latham Smith and Bingjie Tang and Ruchik Thaker and Matthew Trepte and Karl Van Wyk and
    Fangzhou Yu and Alex Millane and Vikram Ramasamy and Remo Steiner and Sangeeta Subramanian and
    Clemens Volk and CY Chen and Neel Jawale and Ashwin Varghese Kuruttukulam and Michael A. Lin and
    Ajay Mandlekar and Karsten Patzwaldt and John Welsh and Huihua Zhao and Fatima Anes and
    Jean-Francois Lafleche and Nicolas Mo{\"e}nne-Loccoz and Soowan Park and Rob Stepinski and
    Dirk Van Gelder and Chris Amevor and Jan Carius and Jumyung Chang and Anka He Chen and
    Pablo de Heras Ciechomski and Gilles Daviet and Mohammad Mohajerani and Julia von Muralt and
    Viktor Reutskyy and Michael Sauter and Simon Schirm and Eric L. Shi and Pierre Terdiman and
    Kenny Vilella and Tobias Widmer and Gordon Yeoman and Tiffany Chen and Sergey Grizan and
    Cathy Li and Lotus Li and Connor Smith and Rafael Wiltz and Kostas Alexis and Yan Chang and
    David Chu and Linxi ``Jim'' Fan and Farbod Farshidian and Ankur Handa and Spencer Huang and
    Marco Hutter and Yashraj Narang and Soha Pouya and Shiwei Sheng and Yuke Zhu and Miles Macklin and
    Adam Moravanszky and Philipp Reist and Yunrong Guo and David Hoeller and Gavriel State},
  journal = {arXiv preprint arXiv:2511.04831},
  year    = {2025},
  doi     = {10.48550/arXiv.2511.04831},
  url     = {https://arxiv.org/abs/2511.04831}
}

@article{sundaralingam2023curobo,
  title   = {{cuRobo}: Parallelized Collision-Free Minimum-Jerk Robot Motion Generation},
  author  = {Sundaralingam, Balakumar and Hari, Siva Kumar Sastry and Fishman, Adam and Garrett, Caelan and Van Wyk, Karl and Blukis, Valts and Millane, Alexander and Oleynikova, Helen and Handa, Ankur and Ramos, Fabio and Ratliff, Nathan and Fox, Dieter},
  journal = {arXiv preprint arXiv:2310.17274},
  year    = {2023}
}

@article{zhang2026unexpected,
  title   = {An Unexpected Robot Policy: Early Evaluations of {GPT-6 Astra} on {RoboDojo} and Beyond},
  author  = {Zhang, Wenbo and Wang, Kaixuan and Ouyang, Yutao and Huang, Xiaoyu and Li, Liyang and Su, Kailun and Jin, Weiyang and Chai, Wenhao and Liang, Haotian and Dou, Zhiyang and Chen, Yue and Chen, Tianxing},
  journal = {arXiv preprint arXiv:2609.24170},
  year    = {2026}
}

@inproceedings{liao2024reasoning,
  title={Reasoning paths with reference objects elicit quantitative spatial reasoning in large vision-language models},
  author={Liao, Yuan-Hong and Mahmood, Rafid and Fidler, Sanja and Acuna, David},
  booktitle={Proceedings of the 2024 Conference on Empirical Methods in Natural Language Processing},
  pages={17028--17047},
  year={2024}
}

@inproceedings{NEURIPS2024_f38cb4cf,
  author = {Cheng, An-Chieh and Yin, Hongxu and Fu, Yang and Guo, Qiushan and Yang, Ruihan and Kautz, Jan and Wang, Xiaolong and Liu, Sifei},
  booktitle = {Advances in Neural Information Processing Systems},
  doi = {10.52202/079017-4293},
  editor = {A. Globerson and L. Mackey and D. Belgrave and A. Fan and U. Paquet and J. Tomczak and C. Zhang},
  pages = {135062--135093},
  publisher = {Curran Associates, Inc.},
  title = {{SpatialRGPT}: Grounded Spatial Reasoning in Vision-Language Models},
  url = {https://proceedings.neurips.cc/paper_files/paper/2024/file/f38cb4cf9a5eaa92b3cfa481832719c6-Paper-Conference.pdf},
  volume = {37},
  year = {2024}
}

@inproceedings{xi2026metric,
  title={{Metric-Bench}: Exploring In-context Spatial Metric Reasoning in {VLMs} for Indoor Scenes},
  author={Xi, Yuling and Zhang, Haokai and Zhu, Muzhi and Zhong, Hao and Du, Zongze and Zhao, Hengyu and Jing, Chenchen and Yin, Yufei and Qin, Bin and Yang, Yongjie and others},
  booktitle={European Conference on Computer Vision},
  pages={284--301},
  year={2026},
  organization={Springer}
}

@inproceedings{song2025robospatial,
  title={{RoboSpatial}: Teaching spatial understanding to {2D} and {3D} vision-language models for robotics},
  author={Song, Chan Hee and Blukis, Valts and Tremblay, Jonathan and Tyree, Stephen and Su, Yu and Birchfield, Stan},
  booktitle={2025 IEEE/CVF Conference on Computer Vision and Pattern Recognition (CVPR)},
  pages={15768--15780},
  year={2025},
  organization={IEEE}
}

@article{james2020rlbench,
  title={{RLBench}: The robot learning benchmark \& learning environment},
  author={James, Stephen and Ma, Zicong and Arrojo, David Rovick and Davison, Andrew J},
  journal={IEEE Robotics and Automation Letters},
  volume={5},
  number={2},
  pages={3019--3026},
  year={2020},
  publisher={IEEE}
}

@article{mees2022calvin,
  title={{CALVIN}: A benchmark for language-conditioned policy learning for long-horizon robot manipulation tasks},
  author={Mees, Oier and Hermann, Lukas and Rosete-Beas, Erick and Burgard, Wolfram},
  journal={IEEE Robotics and Automation Letters},
  volume={7},
  number={3},
  pages={7327--7334},
  year={2022},
  publisher={IEEE}
}

@article{liu2023libero,
  title={{LIBERO}: Benchmarking knowledge transfer for lifelong robot learning},
  author={Liu, Bo and Zhu, Yifeng and Gao, Chongkai and Feng, Yihao and Liu, Qiang and Zhu, Yuke and Stone, Peter},
  journal={Advances in Neural Information Processing Systems},
  volume={36},
  pages={44776--44791},
  year={2023}
}

@misc{zhang2026vabench,
      title={{VABench}: Measuring Embodied Spatial Intelligence through Visual Demonstrations, Active Perception, and Metric Control},
      author={Zhongbo Zhang and Jiayi Jin and Yifan Wang and Zaibin Zhang and Haiwen Diao and Lijun Wang and Huchuan Lu},
      year={2026},
      eprint={2609.19554},
      howpublished={arXiv preprint arXiv:2609.19554},
      archivePrefix={arXiv},
      primaryClass={cs.RO},
      url={https://arxiv.org/abs/2609.19554}, 
}

@misc{zhou2026gptgear,
      title={Large Multimodal Models for Direct Robot Control: {GPT-6} as a Beginning},
      author={Youwei Zhou and Bohan Hou and Yankai Fu and Yaoxu Lyu and Yifan Ye and Shilin Shan and Chen Guo and Jiaming Liu and Ran He and Caifeng Shan and Shanghang Zhang and Jianfei Yang and Zhihe Lu},
      year={2026},
      eprint={2610.28259},
      howpublished={arXiv preprint arXiv:2610.28259},
      archivePrefix={arXiv},
      primaryClass={cs.RO},
      url={https://arxiv.org/abs/2610.28259}, 
}

@misc{wu2026labimus,
      title={Labimus: A Simulation and Benchmark for Humanoid Dexterous Manipulation in Chemical Laboratory}, 
      author={Yuhan Wu and Zhao Jin and Tao Li and Yuheng Zhang and Zhichao Wang and Shuo Wang and Jun Jiang and Xiaobo Li and Yanyong Zhang and Jian Tang and Zhengping Che and Yan Xia},
      year={2026},
      eprint={2606.31037},
      howpublished={arXiv preprint arXiv:2606.31037},
      archivePrefix={arXiv},
      primaryClass={cs.RO},
      url={https://arxiv.org/abs/2606.31037}, 
}

@misc{hong2026esibench,
      title={{ESI-Bench}: Towards Embodied Spatial Intelligence that Closes the Perception-Action Loop},
      author={Yining Hong and Jiageng Liu and Han Yin and Manling Li and Leonidas Guibas and Li Fei-Fei and Jiajun Wu and Yejin Choi},
      year={2026},
      eprint={2605.18746},
      howpublished={arXiv preprint arXiv:2605.18746},
      archivePrefix={arXiv},
      primaryClass={cs.CV},
      url={https://arxiv.org/abs/2605.18746}, 
}

@misc{chen2026behaviorspatial,
      title={{BEHAVIOR-Spatial} Benchmark: Evaluating Spatial Understanding for Robotics},
      author={Sirui Chen and Huang Huang and Qineng Wang and Wenlong Huang and Manling Li and Ruohan Zhang and Li Fei-Fei and Jiajun Wu},
      year={2026},
      eprint={2610.34051},
      howpublished={arXiv preprint arXiv:2610.34051},
      archivePrefix={arXiv},
      primaryClass={cs.RO},
      url={https://arxiv.org/abs/2610.34051}, 
}

@misc{li2026motormind,
      title={{MotorMind}: Scaffolding General Vision Language Models for Zero-Shot Robot Manipulation},
      author={Bingxuan Li and Siqi Song and Yizhuo Wu and Jiarui Yao and Tong Zhang and Huan Zhang},
      year={2026},
      eprint={2609.38078},
      howpublished={arXiv preprint arXiv:2609.38078},
      archivePrefix={arXiv},
      primaryClass={cs.RO},
      url={https://arxiv.org/abs/2609.38078}, 
}

@misc{geminirobotics2025robotics15,
      title={{Gemini Robotics 1.5}: Pushing the Frontier of Generalist Robots with Advanced Embodied Reasoning, Thinking, and Motion Transfer},
      author={{Gemini Robotics Team}},
      year={2025},
      eprint={2510.03342},
      howpublished={arXiv preprint arXiv:2510.03342},
      archivePrefix={arXiv},
      primaryClass={cs.RO},
      url={https://arxiv.org/abs/2510.03342}, 
}

@InProceedings{pmlr-v270-kim25c,
  title = {{OpenVLA: An Open-Source Vision-Language-Action Model}},
  author = {Kim, Moo Jin and Pertsch, Karl and Karamcheti, Siddharth and Xiao, Ted and Balakrishna, Ashwin and Nair, Suraj and Rafailov, Rafael and Foster, Ethan P and Sanketi, Pannag R and Vuong, Quan and Kollar, Thomas and Burchfiel, Benjamin and Tedrake, Russ and Sadigh, Dorsa and Levine, Sergey and Liang, Percy and Finn, Chelsea},
  booktitle = {Proceedings of The 8th Conference on Robot Learning},
  pages = {2679--2713},
  year = {2025},
  editor = {Agrawal, Pulkit and Kroemer, Oliver and Burgard, Wolfram},
  volume = {270},
  series = {Proceedings of Machine Learning Research},
  month = {06--09 Nov},
  publisher = {PMLR},
  url = {https://proceedings.mlr.press/v270/kim25c.html}
}

@INPROCEEDINGS{BlackK-RSS-25,
  AUTHOR = {Kevin Black AND Noah Brown AND Danny Driess AND Adnan Esmail AND Michael Robert Equi AND Chelsea Finn AND Niccolo Fusai AND Lachy Groom AND Karol Hausman AND Brian Ichter AND Szymon Jakubczak AND Tim Jones AND Liyiming Ke AND Sergey Levine AND Adrian Li-Bell AND Mohith Mothukuri AND Suraj Nair AND Karl Pertsch AND Lucy Xiaoyang Shi AND Laura Smith AND James Tanner AND Quan Vuong AND Anna Walling AND Haohuan Wang AND Ury Zhilinsky},
  TITLE = {{$\pi_{0}$: A Vision-Language-Action Flow Model for General Robot Control}},
  BOOKTITLE = {Proceedings of Robotics: Science and Systems},
  YEAR = {2025},
  ADDRESS = {Los Angeles, CA, USA},
  MONTH = {June},
  DOI = {10.15607/RSS.2025.XXI.010}
    }

@InProceedings{pmlr-v305-black25a,
  title = {{$\pi_{0.5}$: a Vision-Language-Action Model with Open-World Generalization}},
  author = {Black, Kevin and Brown, Noah and Darpinian, James and Dhabalia, Karan and Driess, Danny and Esmail, Adnan and Equi, Michael Robert and Finn, Chelsea and Fusai, Niccolo and Galliker, Manuel Y.
and Ghosh, Dibya and Groom, Lachy and Hausman, Karol and Ichter, Brian and Jakubczak, Szymon and Jones, Tim and Ke, Liyiming and LeBlanc, Devin and Levine, Sergey and Li-Bell, Adrian and Mothukuri, Mohith and Nair, Suraj and Pertsch, Karl and Ren, Allen Z.
and Shi, Lucy Xiaoyang and Smith, Laura and Springenberg, Jost Tobias and Stachowicz, Kyle and Tanner, James and Vuong, Quan and Walke, Homer and Walling, Anna and Wang, Haohuan and Yu, Lili and Zhilinsky, Ury},
  booktitle = {Proceedings of The 9th Conference on Robot Learning},
  pages = {17--40},
  year = {2025},
  editor = {Lim, Joseph and Song, Shuran and Park, Hae-Won},
  volume = {305},
  series = {Proceedings of Machine Learning Research},
  month = {27--30 Sep},
  publisher = {PMLR},
  url = {https://proceedings.mlr.press/v305/black25a.html}
}

@inproceedings{ICLR2026_630d2938,
 author = {Zheng, Jinliang and Li, Jianxiong and Wang, Zhihao and Liu, Dongxiu and Kang, Xirui and Feng, Yuchun and Zheng, Yinan and Zou, Jiayin and Chen, Yilun and Zeng, Jia and Wang, Tai and Zhang, Ya-Qin and Liu, Jingjing and Zhan, Xianyuan},
 booktitle = {International Conference on Learning Representations},
 editor = {C. Vondrick and B. Hariharan and C. Raffel and L. Pinto and D. Yang and A. Faust},
 pages = {60580--60606},
 title = {{X-VLA: Soft-Prompted Transformer as Scalable Cross-Embodiment Vision-Language-Action Model}},
 url = {https://proceedings.iclr.cc/paper_files/paper/2026/file/630d293833e09e1ecd892a898a20b074-Paper-Conference.pdf},
 volume = {2026},
 year = {2026}
}

@InProceedings{pmlr-v229-zitkovich23a,
  title = {{RT-2: Vision-Language-Action Models Transfer Web Knowledge to Robotic Control}},
  author = {Zitkovich, Brianna and Yu, Tianhe and Xu, Sichun and Xu, Peng and Xiao, Ted and Xia, Fei and Wu, Jialin and Wohlhart, Paul and Welker, Stefan and Wahid, Ayzaan and Vuong, Quan and Vanhoucke, Vincent and Tran, Huong and Soricut, Radu and Singh, Anikait and Singh, Jaspiar and Sermanet, Pierre and Sanketi, Pannag R. and Salazar, Grecia and Ryoo, Michael S.
and Reymann, Krista and Rao, Kanishka and Pertsch, Karl and Mordatch, Igor and Michalewski, Henryk and Lu, Yao and Levine, Sergey and Lee, Lisa and Lee, Tsang-Wei Edward and Leal, Isabel and Kuang, Yuheng and Kalashnikov, Dmitry and Julian, Ryan and Joshi, Nikhil J.
and Irpan, Alex and Ichter, Brian and Hsu, Jasmine and Herzog, Alexander and Hausman, Karol and Gopalakrishnan, Keerthana and Fu, Chuyuan and Florence, Pete and Finn, Chelsea and Dubey, Kumar Avinava and Driess, Danny and Ding, Tianli and Choromanski, Krzysztof Marcin and Chen, Xi and Chebotar, Yevgen and Carbajal, Justice and Brown, Noah and Brohan, Anthony and Arenas, Montserrat Gonzalez and Han, Kehang},
  booktitle = {Proceedings of The 7th Conference on Robot Learning},
  pages = {2165--2183},
  year = {2023},
  editor = {Tan, Jie and Toussaint, Marc and Darvish, Kourosh},
  volume = {229},
  series = {Proceedings of Machine Learning Research},
  month = {06--09 Nov},
  publisher = {PMLR},
  url = {https://proceedings.mlr.press/v229/zitkovich23a.html}
}

@inproceedings{ICLR2025_49f80e4d,
 author = {Liu, Songming and Wu, Lingxuan and Li, Bangguo and Tan, Hengkai and Chen, Huayu and Wang, Zhengyi and Xu, Ke and Su, Hang and Zhu, Jun},
 booktitle = {International Conference on Learning Representations},
 editor = {Y. Yue and A. Garg and N. Peng and F. Sha and R. Yu},
 pages = {29982--30009},
 title = {{RDT-1B: a Diffusion Foundation Model for Bimanual Manipulation}},
 url = {https://proceedings.iclr.cc/paper_files/paper/2025/file/49f80e4d2471ad4f2edf4f5f1ab62339-Paper-Conference.pdf},
 volume = {2025},
 year = {2025}
}

@inproceedings{ICLR2026_748becc4,
 author = {Kim, Moo Jin and Gao, Yihuai and Lin, Tsung-Yi and Lin, Yen-Chen and Ge, Yunhao and Lam, Grace and Liang, Percy and Song, Shuran and Liu, Ming-Yu and Finn, Chelsea and Gu, Jinwei},
 booktitle = {International Conference on Learning Representations},
 editor = {C. Vondrick and B. Hariharan and C. Raffel and L. Pinto and D. Yang and A. Faust},
 pages = {71531--71552},
 title = {{Cosmos Policy: Fine-Tuning Video Models for Visuomotor Control and Planning}},
 url = {https://proceedings.iclr.cc/paper_files/paper/2026/file/748becc400a57c0e31cfe6a2e7951467-Paper-Conference.pdf},
 volume = {2026},
 year = {2026}
}

@INPROCEEDINGS{LiL-RSS-26,
  AUTHOR = {Lin Li AND Qihang Zhang AND Yiming Luo AND Shuai Yang AND Ruilin Wang AND Luyao Zhang AND Mingrui Yu AND Zelin Gao AND Nan Xue AND Boyu Zhou AND Xing Zhu AND Mingyu Ding AND Yujun Shen AND Yinghao Xu},
  TITLE = {{Causal World Modeling for Robot Control}},
  BOOKTITLE = {Proceedings of Robotics: Science and Systems},
  YEAR = {2026},
  ADDRESS = {Sydney, Australia},
  MONTH = {July},
  DOI = {10.15607/RSS.2026.XXII.016}
    }

@misc{ye2026dreamzero,
 title = {{World Action Models are Zero-shot Policies}},
 author = {Seonghyeon Ye and Yunhao Ge and Kaiyuan Zheng and Shenyuan Gao and Sihyun Yu and George Kurian and Suneel Indupuru and You Liang Tan and Chuning Zhu and Jiannan Xiang and Ayaan Malik and Kyungmin Lee and William Liang and Nadun Ranawaka and Jiasheng Gu and Yinzhen Xu and Guanzhi Wang and Fengyuan Hu and Avnish Narayan and Johan Bjorck and Jing Wang and Gwanghyun Kim and Dantong Niu and Ruijie Zheng and Yuqi Xie and Jimmy Wu and Qi Wang and Ryan Julian and Danfei Xu and Yilun Du and Yevgen Chebotar and Scott Reed and Jan Kautz and Yuke Zhu and Linxi {"Jim"} Fan and Joel Jang},
 year = {2026},
 eprint = {2602.15922},
 howpublished={arXiv preprint arXiv:2602.15922},
 archivePrefix = {arXiv},
 primaryClass = {cs.RO},
 url = {https://arxiv.org/abs/2602.15922}
}

@InProceedings{Bi_2026_CVPR,
  author = {Bi, Hongzhe and Tan, Hengkai and Xie, Shenghao and Wang, Zeyuan and Huang, Shuhe and Liu, Haitian and Zhao, Ruowen and Feng, Yao and Xiang, Chendong and Rong, Yinze and Zhao, Hongyan and Liu, Hanyu and Su, Zhizhong and Ma, Lei and Su, Hang and Zhu, Jun},
  title = {{Motus: A Unified Latent Action World Model}},
  booktitle = {Proceedings of the IEEE/CVF Conference on Computer Vision and Pattern Recognition (CVPR)},
  month = {June},
  year = {2026},
  pages = {35101-35113} }

@inproceedings{yuan2026fastwam,
 title = {{Fast-WAM: Do World Action Models Need Test-time Future Imagination?}},
 author = {Tianyuan Yuan and Zibin Dong and Yicheng Liu and Hang Zhao},
 booktitle = {Advances in Neural Information Processing Systems},
 year = {2026},
 note = {Accepted; forthcoming},
 url = {https://openreview.net/forum?id=mBYJRAFq7D}
}

@INPROCEEDINGS{ZhuC-RSS-25,
  AUTHOR = {Chuning Zhu AND Raymond Yu AND Siyuan Feng AND Benjamin Burchfiel AND Paarth Shah AND Abhishek Gupta},
  TITLE = {{Unified World Models: Coupling Video and Action Diffusion for Pretraining on Large Robotic Datasets}},
  BOOKTITLE = {Proceedings of Robotics: Science and Systems},
  YEAR = {2025},
  ADDRESS = {Los Angeles, CA, USA},
  MONTH = {June},
  DOI = {10.15607/RSS.2025.XXI.015}
    }

@misc{openai2026gpt6astra,
  author = {{OpenAI}},
  title = {{GPT-6 Astra System Card}},
  year = {2026},
  url = {https://deploymentsafety.openai.com/gpt-6-astra}
}

@misc{openai2026gpt61sol,
  author = {{OpenAI}},
  title = {{Addendum to GPT-6 Astra System Card: GPT-6.1 Sol}},
  year = {2026},
  url = {https://deploymentsafety.openai.com/gpt-6-1-sol}
}

@misc{openai2026gpt61terra,
  author = {{OpenAI}},
  title = {{Addendum to GPT-6 Astra System Card: GPT-6.1 Terra}},
  year = {2026},
  url = {https://deploymentsafety.openai.com/gpt-6-1-terra}
}

@misc{openai2026gpt6luna,
  author = {{OpenAI}},
  title = {{Introducing GPT-6 Sol and Luna}},
  year = {2026},
  url = {https://openai.com/index/introducing-gpt-6-sol-and-luna/}
}

@misc{anthropic2026opus55,
  author = {{Anthropic}},
  title = {{Introducing Claude Opus 5.5}},
  year = {2026},
  url = {https://www.anthropic.com/claude-opus-5-5}
}

@misc{deepseekai2026deepseekv41flash,
  title = {{DeepSeek-V4.1-Flash: Pushing the Limits of KV Cache Compression}},
  author = {{DeepSeek-AI}},
  year = {2026},
  url = {https://huggingface.co/deepseek-ai/DeepSeek-V4.1-Flash}
}

@misc{qwen38,
  title = {{Qwen3.8-Max: A New Bar for Coding and Cowork}},
  url = {https://qwen.ai/blog?id=qwen3.8},
  author = {{Qwen Team}},
  month = {August},
  year = {2026}
}

@misc{moonshot2026kimik31pro,
  author = {{Moonshot AI}},
  title = {{Introducing Kimi K3.1 Pro}},
  year = {2026},
  url = {https://www.kimi.com/en/blog/kimi-k3-1-pro}
}

@misc{google2026gemini4hydrogen,
  author = {{Google DeepMind}},
  title = {{Gemini 4 Hydrogen: Model Card}},
  year = {2026},
  url = {https://deepmind.google/models/model-cards/gemini-4-hydrogen/}
}

@article{chen2026robodojo,
  title={{RoboDojo}: A Unified Sim-and-Real Benchmark for Comprehensive Evaluation of Generalist Robot Manipulation Policies},
  author={Chen, Tianxing and Chen, Yue and Li, Zixuan and Tang, Junyuan and Su, Kailun and Lu, Haoran and Wan, Weijie and Chen, Baijun and Liu, Songling and Yan, Haowen and Su, Honghao and others},
  journal={arXiv preprint arXiv:2607.04434},
  year={2026}
}

@inproceedings{fan-etal-2026-robospa,
  title = {{R}obo{SPA}: Can {VLA} Models Go Beyond Simple Scenes and Short-Horizon Tasks?},
  author = {Fan, Zhenxuan and Zhang, Bo and Lin, Yutong and Yuan, Yuqian and Lin, Juekai and Liang, Liang and Huang, Zhuoyi and Zhang, Wenqiao and Li, Juncheng and Tang, Siliang and Xiao, Jun and Zhuang, Yueting},
  editor = {Lee, Hung-Yi and Dev, Sunipa and Li, Junyi Jessy and Elliott, Desmond},
  booktitle = {Proceedings of the 2026 Conference on Empirical Methods in Natural Language Processing},
  month = oct,
  year = {2026},
  address = {Budapest, Hungary},
  publisher = {Association for Computational Linguistics},
  url = {https://aclanthology.org/2026.emnlp-main.1021/},
  doi = {10.18653/2026.emnlp-main.1021},
  pages = {23457--23492},
  isbn = {979-8-89176-459-0}
}
